\documentclass[11pt]{article}

\usepackage[utf8]{inputenc}
\usepackage[T1]{fontenc}
\usepackage[margin=1in]{geometry}
\usepackage{lmodern}
\usepackage{microtype}
\usepackage{amsmath,amssymb,amsthm,bm}
\usepackage{graphicx,xcolor}
\usepackage{booktabs,multirow,array}
\usepackage{caption,subcaption}
\usepackage{enumitem}
\usepackage{algorithm,algpseudocode}
\usepackage{authblk}
\usepackage[title]{appendix}
\usepackage[round,authoryear]{natbib}
\usepackage[colorlinks=true,linkcolor=blue,citecolor=blue,urlcolor=blue]{hyperref}

\newtheorem{lemma}{Lemma}
\newtheorem{proposition}{Proposition}
\newtheorem{observation}{Observation}
\theoremstyle{remark}
\newtheorem{remark}{Remark}

\hypersetup{
  pdftitle={Learning to Accelerate the Weighted Sum Method for Multi-Objective Combinatorial Optimization},
  pdfauthor={Taniya Shaji, Abhay Sobhanan, Hadi Charkhgard}
}

\title{\textbf{Learning to Accelerate the Weighted Sum Method for Multi-Objective Combinatorial Optimization}}

\author[1]{Taniya Shaji}
\author[1,*]{Abhay Sobhanan}
\author[2]{Hadi Charkhgard}
\affil[1]{Decision Sciences Area, Indian Institute of Management Bangalore, Bengaluru, India}
\affil[2]{Department of Industrial and Management Systems Engineering, University of South Florida, Tampa, United States}
\affil[ ]{\texttt{taniya.shaji@iimb.ac.in}, \texttt{abhay.sobhanan@iimb.ac.in}, \texttt{hcharkhgard@usf.edu}}
\affil[*]{Corresponding author}
\date{}

\begin{document}
\maketitle

\begin{abstract}
\noindent
Weighted-sum scalarization reduces a multi-objective integer program to a single-objective problem for each weight vector. Exact algorithms select these weights systematically to enumerate all extreme supported nondominated (ESN) points; however, a substantial fraction of their solves merely verify that no additional ESN points exist within a given region. When the search maintains the convex hull of the discovered points, the total number of solves required for complete enumeration is invariant to the discovery order. Consequently, any computational acceleration must come from discovering points earlier or terminating the search sooner. We propose the Stage Search Algorithm (SSA), in which a neural network trained on solved instances estimates, for each unexplored facet of the hull, the probability that solving its weighted-sum problem yields a new ESN point. SSA explores the most promising facet first and stops when no facet is promising enough, using a threshold calibrated to meet a target recall; without this rule, it is exact. On bi- and tri-objective knapsack and traveling salesman instances, SSA finds the most ESN points for a fixed budget of solves in almost all settings. For three objectives, it also reaches the target number of ESN points with about half as many solves as the exact algorithm. With its stopping rule, SSA recovers at least 83.8\% of the ESN points in 44–84\% of the time of a complete search. One model per problem class and number of objectives serves all instance sizes. Since SSA only selects weights, it is compatible with any exact single-objective solver.
\end{abstract}


\section{Introduction}
Many real-world optimization problems involve multiple conflicting objectives that must be optimized simultaneously subject to a set of constraints. When the decision variables are restricted to integer values, the problem is a multi-objective integer program (MOIP), which can be formulated as
\begin{equation*}
\begin{aligned}
    \max \quad & \bm{f}(\bm{x})
    = \left(f_1(\bm{x}), f_2(\bm{x}), \ldots, f_p(\bm{x})\right) \\
    \text{s.t.} \quad
    & \bm{x} \in X,
\end{aligned}
\end{equation*}
where $p \geq 2$ is the number of objective functions, $\bm{x} = (x_1, x_2, \ldots, x_n)$ is the vector of integer decision variables, and $X \subseteq \mathbb{Z}^n$ denotes the feasible region defined by the constraints. 

Since the objectives of an MOIP typically conflict, no feasible solution, in general, maximizes all of them simultaneously. Let $\mathcal{Y}=\bm f(X)=\{\bm f(\bm x):\bm x\in X\}
\subset\mathbb{R}^p$ be the image of $X$ in the objective space. A point $\bm y'\in\mathbb{R}^p$ dominates $\bm y\in\mathbb{R}^p$ if $y'_q\ge y_q$ for $q=1,\ldots,p$ and $y'_q>y_q$ for at least one $q$.
A feasible solution $\bm x'\in X$ is efficient (or Pareto optimal) if there is no
$\bm x\in X$ such that $\bm f(\bm x)$ dominates $\bm f(\bm x')$; its image $\bm f(\bm x')$ is then a nondominated point. The set of all nondominated points, $\mathcal{Y}_N$, is the nondominated frontier (or Pareto front). Solving an MOIP therefore amounts to identifying a set of trade-offs rather than a single optimal solution. 
Single-objective methods do not apply directly to an MOIP, and exact multi-objective methods are computationally demanding \citep{pettersson2020multiobjective}. A common approach is to aggregate the objectives into a single weighted objective \citep{ehrgott2006discussion}. 
The weighted-sum method, in which each objective receives a nonnegative weight that reflects its relative importance, is among the most widely used scalarization techniques. Although the method is simple, the solution it returns depends on the choice of weights.
\citet{Marler2010} show that a weight may be interpreted as a local approximation of the decision maker's preference. For a $p$-objective maximization problem, the weighted-sum problem is
\begin{equation}
\begin{aligned}
\max \quad F_{\bm{\lambda}}(\bm{x})
=& \sum_{q=1}^{p} \lambda_q f_q(\bm{x}) \\
\text{s.t.} \quad
& \bm{x} \in X,
\end{aligned}
\label{eq:weighted_sum}
\end{equation}
where $\bm{\lambda}=(\lambda_1,\ldots,\lambda_p),$ $\lambda_q \geq 0$ is the weight assigned to objective $q$, satisfying 
\begin{equation}
\sum_{q=1}^{p} \lambda_q = 1.
\end{equation}

Varying the weight vector $\bm{\lambda}$ yields different optimal solutions, each representing a different trade-off among the objectives. However, the weighted-sum method can identify only supported nondominated points. 
A nondominated point is supported if it is the image of an optimal solution of \eqref{eq:weighted_sum} for some weight vector with $\lambda_q>0$ for $q=1,\ldots,p$. 
The supported points lie on the nondominated part of the boundary of $\operatorname{conv}(\mathcal{Y})$. A supported point is extreme if it is a vertex of $\operatorname{conv}(\mathcal{Y})$, that is, if it is not a convex combination of other points of $\mathcal{Y}$ \citep{przybylski2010recursive}. This study focuses on these extreme supported nondominated (ESN) points.
ESN points provide a decision maker with a compact set of well-spread trade-offs; they are computed in the first phase of two-phase methods \citep{Visee1998}, and they define convex bound sets for multi-objective branch and bound \citep{Ehrgott2007bound, Sourd2008, Przybylski2017}. As each weighted-sum problem is itself an integer program, the number of weighted-sum problems solved (hereafter, \emph{solves}) is a common measure of the computational effort required to compute them \citep{Heldmann2026, Przybylski2019, Boekler2015}.
Traditional exact algorithms, such as dichotomic search, generate weight vectors systematically rather than selecting them arbitrarily. Each weight vector is computed from previously identified ESN points so that the corresponding solve either yields a new ESN point or certifies that the associated region contains none. 

The classical exact methods used as benchmarks in this study are the parametric or dichotomic search (CAN) of \citet{Cohon1978} and \citet{Aneja1979} for bi-objective problems, and the exact algorithm (ExA) of \citet{Ozpeynirci2010} for more than two objectives. Both methods exploit the geometric structure of $\operatorname{conv}(\mathcal{Y})$. For bi-objective problems, the segments joining consecutive ESN points form the nondominated part of the boundary of $\operatorname{conv}(\mathcal{Y})$; for three objectives, these segments are replaced by triangular facets. Many weight vectors yield an ESN point that is already known, and these methods cannot determine in advance whether a given weight vector will yield a new point. To guarantee that all ESN points are found, these methods examine every segment or facet of the frontier and therefore solve a large number of weighted-sum problems. This results in a high ratio of solves to distinct ESN points.

Reordering the solves alone cannot reduce this cost. If every new point returned is an ESN point, a complete search over the facets of the current hull requires exactly $2m-1$ ($p=2$) or $3m+1$ ($p=3$) solves irrespective of their order, where $m$ denotes the number of ESN points; of these, $m-1$ or $2m+1$ serve only to certify facets of the final hull (Observation~\ref{obs:count}). Any acceleration must therefore rest on two decisions: an \emph{order} that identifies points early, so that the search remains useful under any budget, and a \emph{stopping rule} that omits certification solves that are unlikely to reveal a new point. Both decisions depend on observable geometric features of the open facets, which makes them natural candidates for learning. We address this inefficiency with a neural network that predicts which regions of the frontier are likely to contain new ESN points. We evaluate the approach on the multi-objective knapsack and traveling salesman problems. The main contributions of this study are as follows:
\begin{itemize}[noitemsep]
    \item We propose the Stage Search Algorithm (SSA), which maintains the convex hull of the points identified so far and treats each unsolved facet of this hull with a positive normal as an open stage. SSA learns which open stage to solve next and when to terminate. Without the stopping rule, SSA finds every ESN point, as the exact algorithms do, and the number of solves of a complete run does not depend on the order, a fact that follows from classical counting arguments. Since SSA only chooses the weights, it can be combined with any exact solver for the weighted-sum problems.
    \item A multilayer perceptron, trained by supervised learning, predicts the probability that solving a stage yields a new ESN point. SSA terminates when the highest score among the open stages falls below a single threshold $\tau$, which is chosen on separate validation instances as the largest value that retains at least 80\% of the ESN points on at least 90\% of these instances. 
    \item On bi- and tri-objective knapsack and traveling salesman instances, SSA is compared with the exact algorithms CAN and ExA, and with three heuristics. The ablation study that varies the order and the stopping rule separately isolates the contribution of each learned component. Relative to ordering by facet area, the  learned order reduces the number of solves needed to reach a target number of points by 10--32\% for three objectives. Additionally, the learned stopping rule meets its recall target more reliably than simply stopping once the remaining open facets become small, whereas on the TSP simple size-based rules are competitive.
\end{itemize}

The remainder of the paper is organized as follows. Section~\ref{sec:litreview} reviews related work. Section~\ref{sec:problem} formulates the problem, Section~\ref{sec:ssa} presents SSA, and Section~\ref{sec:benchmark} describes the benchmark algorithms. 
Section~\ref{sec:result} reports the computational results, and Section~\ref{sec:conclusion} concludes with a discussion of limitations and directions for future research.
\section{Literature Review}
\label{sec:litreview}

We review four streams of related work: methods for choosing the weights of weighted-sum scalarization, exact algorithms for ESN points, approximate and early-stopping variants of these algorithms, and the use of machine learning in multi-objective and combinatorial optimization.
\paragraph{Choosing weights for weighted-sum scalarization.}
Uniformly spaced weights generally fail to produce evenly spread nondominated points, and the ordinary weighted-sum method recovers only supported points. \citet{Kim2005} address these issues in bi-objective continuous optimization using an adaptive weighted-sum method, in which the distances between neighboring solutions are used to identify sparsely represented portions of the frontier. Within a decomposition-based evolutionary algorithm for many-objective problems, \citet{Wang2016} assign a local hypercone in the normalized objective space to each weight, and only solutions lying inside that hypercone compete for that weight. In a different combinatorial setting, \citet{Chagas2022} use weighted sums for the bi-objective Traveling Thief Problem and show that randomized weight sampling can be combined with problem-specific heuristics to explore different trade-offs.
These methods adapt the weights to fill gaps in the frontier, but none of them guarantees that all ESN points are found. SSA retains this guarantee when it is run without its stopping rule.

\paragraph{Exact weighted-sum methods for ESN points.}
For bi-objective problems, a more systematic alternative to selecting weights on a fixed grid is the classical parametric or dichotomic search proposed independently by \citet{Cohon1978} and \citet{Aneja1979}. The method begins with the two extreme nondominated points, which are obtained by lexicographic optimization of the two objectives in either order. For two currently adjacent ESN points, the normal to the line joining them determines a weighted-sum direction, and the resulting scalar problem is solved. If it produces a new extreme supported point, that point is inserted between the existing pair and the two newly created intervals are explored. This procedure enumerates all ESN points exactly.

Extending the bi-objective dichotomic idea to three or more objectives is more difficult because the extreme points can no longer be ordered along a single objective. Furthermore, a hyperplane passing through arbitrary known points can have a normal with negative components, which is an invalid weighted-sum direction. \citet{Ozpeynirci2008} studies this problem and develops exact and approximate methods for generating ESN points, which form the basis of the exact algorithm (ExA) of \citet{Ozpeynirci2010}. This method adds specially constructed dummy points to modify the geometry of the objective-space convex hull. The normal of an unexplored facet is used as the next weighted-sum weight, and solving the resulting problem either reveals a new ESN point or proves that no feasible point lies beyond the facet. 
\citet{Przybylski2019} obtain extreme supported points from lower-dimensional subproblems, and then consider nondominated facets of the current convex hull whose normals correspond to positive weights. If a new nondominated extreme point is returned, the convex hull is updated. SSA follows the same scheme, but it orders the facets by a learned score and may stop before all facets have been confirmed. 

The same search can be viewed in the weight space \citep{przybylski2010recursive}. \citet{Benson2002} develop a weight set decomposition algorithm for multi-objective linear programs, in which each efficient extreme outcome is associated with a region of positive weights on which that outcome is optimal. These regions together cover the relevant weight space. \citet{Halffmann2020} use bi-objective dichotomic search along the boundary of the weight space and investigate uncertain edges of the decomposition using line searches. 
Finally, because weighted sums are naturally suited to supported points, methods that compute the entire nondominated set rely on other approaches, such as a two-stage weighted min-max approach \citep{Sayin2005}, a branch-and-bound method \citep{Stidsen2014}, and box-splitting techniques \citep{Daechert2015, boland2015criterion}. 

\paragraph{Approximate and early-stopping variants.}
Several methods trade completeness for fewer solves, but they order the solves and decide when to stop by fixed rules. \citet{Heldmann2026} revisit dichotomic search for settings in which scalarization solves are expensive, approximate, or numerically noisy. They first approximate the boundary of the weight set by refining the longest segments first, then explore interior facets, and can stop at a budget of solves. They also introduce a Pareto knee score that identifies extreme supported points with favorable trade-offs. Sandwich algorithms maintain inner and outer approximations of a convex Pareto set \citep{Rennen2011}, and the chord algorithm refines the segment with the largest approximation error first; \citet{Daskalakis2016} analyze the number of calls it requires. Optimistic linear support orders corner weights by their maximum possible improvement \citep{Roijers2015}. These methods stop at a budget or at a geometric error tolerance. SSA instead learns both its order and its stopping rule from solved instances; it gives no a priori guarantee, but it stops at a recall level calibrated on validation instances.

\paragraph{Learning in multi-objective and combinatorial optimization.}
Multi-objective reinforcement learning learns policies that represent different trade-offs \citep{Roijers2013}. \citet{Mossalam2016} solve a sequence of weighted problems with deep Q-learning, where the next weight is chosen by a fixed rule, so learning solves each weighted problem but does not choose the weights. Other methods train a single network that responds to any weight vector provided by the environment \citep{Abels2019}. Several studies use reinforcement learning and neural networks as fast solvers of combinatorial optimization problems. 
A widely used architecture for such solvers is the attention model of \citet{Kool2019}. \citet{Li2021} employ a predefined set of uniformly distributed weight vectors to formulate single-objective subproblems, each represented by a neural network. Instead of maintaining a separate model for every weight, \citet{Chen2025} model the interaction between the problem instance and the weight vector, thereby improving how a given weight is used by the neural solver. However, the method still assumes that the weights to be evaluated are supplied to the model. 
\citet{Charkhgard2025} apply deep reinforcement learning to the knapsack setting and train a network to solve the scalarized knapsack subproblems. Machine learning is increasingly used to support combinatorial optimization algorithms \citep{Bengio2021, smith1999neural}. A common use is to replace an accurate but expensive decision rule with a cheap learned approximation, as in branching by \citet{Khalil2016} and \citet{alvarez2017machine}. To accelerate exact multi-objective algorithms, \citet{SierraAltamiranda2024} predict which objective an exact criterion space search algorithm should use for its projection. 

Taken together, these studies use learning in two different ways. On the solution side, multi-objective reinforcement learning and neural combinatorial optimization learn to produce a good solution for a given weight vector \citep{Abels2019, Li2021, Chen2025, Charkhgard2025}. On the search side, exact algorithms decide which weight vector to solve next, but they do so with fixed geometric rules \citep{Aneja1979, Ozpeynirci2010, Przybylski2019}, or the next weight is prioritized by a rule-based estimate of its improvement \citep{Mossalam2016}. Learning inside exact multi-objective algorithms has so far been used to choose the projection of a criterion space search \citep{SierraAltamiranda2024} and the variable order of multi-objective decision diagrams \citep{Patel2024}, not the weights. To the best of our knowledge, learning has not been used inside an exact enumeration of ESN points to decide which facet to solve next and when to stop. SSA addresses this gap while retaining the exact search structure: it finds every ESN point when run without the stopping rule, and it uses the learned scorer to order the solves and to stop early. Because SSA only chooses the weights, it can be combined with any solver for the weighted-sum subproblems, including the neural solvers mentioned above \citep{Li2021, Chen2025}, although with an inexact solver a facet can no longer be certified as final.

\section{Problem Formulation}
\label{sec:problem}

We consider multi-objective integer programs with $p\in\{2,3\}$ objectives $\bm{f}(\bm{x})=(f_1(\bm{x}),\ldots,f_p(\bm{x}))$, indexed by $q=1,\ldots,p$ and all maximized over a finite feasible set $X$.
The goal is to identify as many ESN points of an instance as possible while solving as few weighted-sum problems as possible. Formally, a search policy $\pi$ chooses, on the basis of the outcomes of the previous solves, either the next weight vector to solve or to stop. For an instance $I$ drawn from a distribution $\mathcal D$, let $k_\pi(I)$ be the number of solves that $\pi$ performs on $I$ and $\rho_\pi(I)$ the fraction of the ESN points of $I$ that it finds. An ideal policy solves
\begin{equation}
\min_{\pi}\ \mathbb E_{I\sim\mathcal D}\big[k_\pi(I)\big]\quad\text{s.t.}\quad \mathbb P_{I\sim\mathcal D}\big(\rho_\pi(I)\ge\bar\rho\big)\ge1-\alpha,
\label{eq:policy}
\end{equation}
for a recall target $\bar\rho$ and a risk level $\alpha$. Problem~\eqref{eq:policy} cannot be solved directly, because $\mathcal D$ is known only through sampled instances. SSA therefore approximates \eqref{eq:policy} by restricting $\pi$ to best-first searches over the facets of the current hull that stop when the best open facet scores below a threshold $\tau$, and sets the order and the threshold separately. The order comes from a classifier that predicts whether solving a facet returns a new ESN point, so that the facets likely to give new points are solved first. The threshold $\tau$ comes from calibration, where SSA takes the largest $\tau$ for which at least a share $1-\alpha$ of the validation instances reach recall $\bar\rho$, with $\bar\rho=0.8$ and $\alpha=0.1$ (Section~\ref{subsec:ssa_scorer}). We study two problem classes, the multi-objective 0-1 knapsack problem and the multi-objective traveling salesman problem; in both, every weighted-sum problem is solved with \texttt{Gurobi Optimizer}.

\paragraph{Multi-objective 0-1 knapsack problem (MOKP).}
Consider an instance with $n$ items. Each item $j$ has a profit $c_{qj}$ for every objective $q$ and a weight $w_j$, which is distinct from the weight vector $\bm\lambda$ of the objective~\eqref{eq:weighted_sum}. The knapsack has capacity $B$. The problem is formalized as follows:
\begin{equation}
\max_{\bm{x}}\ \Big(\textstyle\sum_{j=1}^n c_{1j}x_j,\ \ldots,\ \sum_{j=1}^n c_{pj}x_j\Big)\quad\text{s.t.}\quad \textstyle\sum_{j=1}^n w_jx_j\le B,\quad \bm{x}\in\{0,1\}^n .
\end{equation}

\paragraph{Multi-objective traveling salesman problem (MOTSP).}
Consider an instance with $n$ cities, and a tour visits every city exactly once and returns to its start. Every objective $q$ has its own city coordinates $(a_{qi},b_{qi})$, and the length of edge $(i,j)$ under objective $q$ is the Euclidean distance $d_{qij}$ between $(a_{qi},b_{qi})$ and $(a_{qj},b_{qj})$. The binary variable $x_{ij}$ equals 1 if the tour uses edge $(i,j)$, $i<j$. The $p$ tour lengths $\sum_{i<j}d_{qij}x_{ij}$ are minimized, which we solve as the maximization of $\sum_{i<j}(-d_{qij})x_{ij}$. Every city has exactly two tour edges, $\sum_{j\neq i}x_{ij}=2$ for $i=1,\ldots,n$, and subtours are excluded by the constraints $\sum_{i,j\in T,\,i<j}x_{ij}\le|T|-1$ for every subset $T\subset\{1,\ldots,n\}$ with $2\le|T|\le n-1$, which are added through a lazy callback whenever an integer solution contains a subtour.

\section{Stage Search Algorithm}
\label{sec:ssa}
SSA maintains the convex hull of the points found so far and refines it one facet at a time. Each facet with a strictly positive normal, a segment for $p=2$ or a triangle for $p=3$, is a \emph{stage} and defines a weight vector. Solving the weighted sum~\eqref{eq:weighted_sum} for a stage either returns a new point beyond the facet, which refines the hull, or certifies that no feasible point lies beyond it, which closes the stage. SSA must therefore decide which open stage to solve next and when to stop. A learned scorer estimates, for each open stage, the probability that solving it returns a new ESN point; SSA solves the open stage with the highest score and stops when no open stage scores at least $\tau$. The proofs of all results in this section are given in Appendix~\ref{sec:proofs}.

\paragraph{Initialization.} For $p=2$, SSA first solves the two extreme weights $(1-\varepsilon,\varepsilon)$ and $(\varepsilon,1-\varepsilon)$, which approximate the two lexicographic optima and give the two extreme points of the frontier. For $p=3$, the hull also contains three dummy points $\bm d^q=2S\bm 1-M\bm e^q$, $q=1,2,3$, where $\bm e^q$ is the $q^\text{th}$ unit vector and $M=10^5S$. Since every objective value lies in $[-S,S]$ (Table~\ref{tab:ssa_parameters}), $\bm d^q$ is much worse than every feasible point in objective $q$ and better in the other two. 
The dummies extend the hull to weight vectors close to the boundary of the weight space. Each dummy corner $\bm d^q$ of a stage makes the component $\lambda_{R,q}$ of its weight very small. 
These dummies differ from those of ExA (Section~\ref{sec:benchmark}), which are better than every feasible point in objective $q$. The search starts from the triangle formed by the three dummies, whose weight vector is $(1/3,1/3,1/3)$; after the first solve, this triangle becomes the bottom face of the hull and is no longer a stage.

\paragraph{Hull updates.} Formally, each facet $R=\{\bm r^1,\ldots,\bm r^p\}$ of the current hull has an outward normal $\bm\nu_R$. The facet is a stage if $\bm\nu_R>\bm 0$, and its weight vector is the normalized normal $\bm\lambda_R=\bm\nu_R/(\bm 1^\top\bm\nu_R)$, whose components sum to one. A stage is \emph{open} until it is solved or removed from the hull. 
Solving~\eqref{eq:weighted_sum} with $\bm{\lambda}_R$ either returns a point $\bm{r}^*$ beyond the hyperplane of $R$ ($\bm{\lambda}_R^\top\bm{r}^*>\bm{\lambda}_R^\top\bm{r}^1$), or shows that no feasible point lies beyond it, so $R$ is a facet of the final hull and is closed. A point beyond $R$ is added to the hull. Every hull facet $F$ that $\bm r^*$ lies beyond, that is, every $F$ with $\bm\lambda_F^\top\bm r^*>\bm\lambda_F^\top\bm r_F^1$, where $\bm\lambda_F$ is the normal of $F$ and $\bm r_F^1$ is any of its vertices, is removed from the hull; if $F$ was still open, it is dropped without being solved. All other facets are kept, so the hull is updated incrementally with $\bm r^*$ as a new vertex rather than recomputed. By Lemma~\ref{lem:update}, a standard property of incremental convex hull algorithms \citep{barber1996quickhull}, replacing only the facets that $\bm r^*$ lies beyond gives exactly the new hull.

\begin{lemma}\label{lem:update}
Let $P$ be the current hull and $\bm r^*\notin P$. A facet of $P$ that $\bm r^*$ does not lie beyond is a facet of $\operatorname{conv}(P\cup\{\bm r^*\})$, and a facet that $\bm r^*$ lies beyond is not. Moreover, every other facet of $\operatorname{conv}(P\cup\{\bm r^*\})$ contains $\bm r^*$.
\end{lemma}
The new facets join $\bm r^*$ to the edges on the boundary of the removed region \citep{barber1996quickhull}. Stages that remain on the hull keep their weights and scores, since these depend only on the stage's corners and on how it was created, and only new stages are scored.

\begin{lemma}\label{lem:positive}
For $p=3$, let $|y_q|\le S$ for all $\bm y\in\mathcal Y$, $M>9S$ and $\bm d^q=2S\bm 1-M\bm e^q$. Every facet of the current hull that contains a point of $\mathcal Y$ has a strictly positive outward normal.
\end{lemma}

\subsection{Algorithm}
\label{subsec:ssa_algorithm}
Algorithm~\ref{alg:ssa} summarizes the search. Each stage is scored once by a learned scorer when it is created. 
SSA always solves the open stage with the highest score, and stops as soon as the highest score among the open stages is below $\tau$. Without the stopping rule ($\tau=0$), SSA finds the complete ESN set, as the exact algorithms do.

\begin{proposition}
\label{prop:exact}
Assume each weighted-sum problem is solved to optimality. With $\tau=0$, SSA terminates after finitely many solves and finds every ESN point whose region of optimal weights meets $\{\bm\lambda:\lambda_q>\eta\ \forall q\}$, where $\eta=\varepsilon$ for $p=2$ and $\eta=3S/M$ for $p=3$.
\end{proposition}

\begin{remark}\label{rem:precision}
Every point returned for a stage is optimal for a strictly positive weight $\bm\lambda_R$, and is therefore a supported nondominated point. A point dominating it would have a strictly larger weighted-sum value. A point added by SSA can thus fail to be an ESN point only if it lies on a face of $\operatorname{conv}(\mathcal{Y})$ without being a vertex, such as on the segment between two ESN points, which requires an exact tie in the weighted-sum problem. 
Hence, the precision of SSA can fall below 100\% only through such ties, which are rare in our experiments.
\end{remark}

\begin{algorithm}[!ht]
\caption{Stage Search Algorithm}
\label{alg:ssa}
\begin{algorithmic}[1]
\Require a problem instance, the trained scorer, a threshold $\tau$
\State $p=2$: solve the two extreme weights; $p=3$: add the three dummy points
\State Build the hull and score its first open stage
\While{an open stage remains}
    \State Take the open stage $R$ with the highest score
    \If{its score is below $\tau$}
        \State \textbf{stop}: no remaining stage is likely to return a new point
    \EndIf
    \State Solve the weighted-sum problem with the weight $\bm{\lambda}_R$
    \If{the solution $\bm{r}^*$ lies beyond $R$ ($\bm{\lambda}_R^\top\bm{r}^*>\bm{\lambda}_R^\top\bm{r}^1$)}
        \State Add $\bm{r}^*$ to the hull and remove the facets $F$ it lies beyond ($\bm{\lambda}_F^\top\bm{r}^*>\bm{\lambda}_F^\top\bm r_F^1$)
        \State Update the hull and score the new stages
    \Else
        \State Close $R$: it is a facet of the final hull
    \EndIf
\EndWhile
\State \Return the distinct nondominated extreme points among the points added to the hull
\end{algorithmic}
\end{algorithm}

A complete run of SSA ($\tau=0$) solves every stage that is ever created, unless it is removed before being solved. 
Observation~\ref{obs:count} shows that, despite this, the total number of solves of a complete run does not depend on the order in which the stages are solved.

\begin{observation}\label{obs:count}
Suppose that every solve, including the two initial solves for $p=2$, that returns a new point returns an ESN point. Then a complete run of SSA uses exactly $2m-1$ solves for $p=2$, and, if the final hull is triangulated using all its vertices, exactly $3m+1$ solves for $p=3$, regardless of the order in which stages are solved.
\end{observation}

The SP-ratio (solves per ESN point found) of a complete run is therefore $2-1/m$ for $p=2$ and $3+1/m$ for $p=3$, whatever the order. A learned order cannot reduce the total number of solves of a complete run. It can only find the ESN points earlier, which Sections~\ref{sec:fixed_target} and~\ref{sec:fixed_budget} measure, and the remaining solves, $m-1$ for $p=2$ and $2m+1$ for $p=3$, only confirm facets of the final hull. These are the solves that the stopping rule aims to avoid. For comparison, box-based search needs at most $2|\mathcal Y_N|-1$ and $3|\mathcal Y_N|-2$ scalarizations to find all nondominated points \citep{Daechert2015}, which is a different output. In our experiments, complete runs used exactly $2m-1$ and $3m+1$ solves.
\subsection{Stage features}
\label{subsec:ssa_features}
Each stage is described by the features in Table~\ref{tab:ssa_features} which are computed after all objective values have been divided by the instance scale $S$ (Table~\ref{tab:ssa_parameters}).

\begin{table}[!ht]
\centering
\caption{Stage features of SSA.}
\label{tab:ssa_features}
\begin{tabular}{lll}
\toprule
\textbf{Feature} & \textbf{$p=2$} & \textbf{$p=3$} \\
\midrule
Smallest weight & $\log_{10}\min_q\lambda_{R,q}$ & $\log_{10}\min_q\lambda_{R,q}$ \\
Size & $\log_{10}\lVert\bm\Delta_R\rVert$ & $\log_{10}A_R$ \\
Spread & $\max_q \Delta_{R,q}$ & $\max_q\,\max_{i,k}|r^i_q-r^k_q|\text{ over real corners }i,k$ \\
Room for a new point & $\log_{10}(\Delta_{R,1}\Delta_{R,2})$ & $\log_{10}\big(\bm{\lambda}_R^\top\bm{u}-\bm{\lambda}_R^\top\bm{r}^1\big)$ \\
Dummy corners & - & share of the corners that are dummy points \\
Depth & $\text{depth}_{R}$ & $\text{depth}_{R}$ \\
Parent gain & $\operatorname{slog}(g_R)$ & $\operatorname{slog}(g_R)$ \\
Instance size & $n/N_{\mathrm{ref}}$ & $n/N_{\mathrm{ref}}$ \\
\bottomrule
\end{tabular}
\end{table}

The weight vector of stage $R$ is $\bm\lambda_R$, with component $\lambda_{R,q}$ for objective $q$, and the smallest weight indicates how close this weight vector is to optimizing a single objective. For $p=2$, $\bm\Delta_R=|\bm{r}^1-\bm{r}^2|/S$ is the component-wise distance of a segment, with components $\Delta_{R,1},\Delta_{R,2}$. For $p=3$, $\bm{r}^1,\bm{r}^2,\bm{r}^3$ are the corners of the triangle normalized by $S$, $A_R$ is the area of the triangle, and $\bm{u}$ is the component-wise maximum of the corners ($u_q=\max_i r^i_q$). A large stage is more likely to have another point beyond it. The spread is the largest difference in a single objective between the corner points, excluding dummy points for $p=3$, and it measures how much trade-off the stage still spans. The room measures how far beyond the stage a new point could lie. For $p=2$, any nondominated point optimal for a weight between the normals of the adjacent segments must lie in the triangle formed by the end points and their component-wise maximum, so the room is proportional to the area of this triangle. For $p=3$, the room is how far the component-wise maximum $\bm{u}$ of the corners lies beyond the plane of the triangle, $\bm{\lambda}_R^\top\bm{u}-\bm{\lambda}_R^\top\bm{r}^1$. Stages with dummy corners lie at the boundary of the weight space, where early solves often return new points.  The depth is the number of splits on the path from the initial stage to $R$, and deep stages are expected to contain fewer new points. 
If stage $R$ was created when the solve of its parent stage $\hat R$ returned $\bm r^*$, the parent gain $g_R=(\bm{\lambda}_{\hat R}^\top\bm{r}^*-\bm{\lambda}_{\hat R}^\top\bm{r}^1_{\hat R})/S$ measures how far $\bm r^*$ lies beyond $\hat R$. 
Here $\operatorname{slog}(x)=\operatorname{sign}(x)\log_{10}(1+|x|)$ compresses large values while keeping the sign.

\subsection{Scorer, Training, and Calibration}
\label{subsec:ssa_scorer}
The scorer predicts, for an open stage $R$, the probability that solving it returns a new ESN point. Its input is the standardized feature vector $\bm z_R$ of Section~\ref{subsec:ssa_features}. A multilayer perceptron with two hidden layers of 64 units maps $\bm z_R$ to a score between 0 and 1:
\begin{equation}
s(R)=\sigma\Big(\bm w_3^\top\operatorname{ReLU}\big(\bm W_2\operatorname{ReLU}(\bm W_1\bm z_R+\bm b_1)
+\bm b_2\big)+b_3\Big),
\label{eq:ssa_scorer}
\end{equation}
where $\sigma$ is the logistic function, $\operatorname{ReLU}(\bm x)=\max\{\bm x,\bm 0\}$ is applied componentwise, $\bm W_1\in\mathbb{R}^{64\times d}$, $\bm W_2\in\mathbb{R}^{64\times64}$, $\bm b_1,\bm b_2, \text{ and }\bm w_3\in\mathbb{R}^{64}$, $b_3\in\mathbb{R}$, and $d$ is the number of features. A stage is scored once, when it is created, and its features and score do not change afterward.

\paragraph{Training.}
For each problem and number of objectives, 20 training instances are generated for each of the five training sizes in Table~\ref{tab:ssa_parameters}. Following \citet{Ozpeynirci2010}, the profits $c_{qj}$ and weights $w_j$ of the knapsack problem are drawn independently from the discrete uniform distribution $\mathcal{U}\{60,\dots,100\}$, and $B=\lfloor\sum_j w_j/2\rfloor$, and all coordinates for the TSP are drawn independently from $\mathcal{U}\{0,\dots,999\}$.
Each instance is solved by Algorithm~\ref{alg:ssa} with stages taken in random order rather than by score, until no open stage remains. By Proposition~\ref{prop:exact}, this search finds every ESN point. Each solve yields one training row consisting of the stage's features, computed just before the solve, and a label. Let $Y_{\mathrm E}$ be the ESN set of the instance, computed by exact algorithms. Each solved stage $R$ receives the label $y_R=1$ if some ESN point lies beyond it, that is, $\max_{\bm y\in Y_{\mathrm E}}\bm\lambda_R^\top\bm y>\bm\lambda_R^\top\bm r^1$, and $y_R=0$ otherwise. Learning the scorer is therefore a binary classification problem. The network minimizes the binary cross-entropy $L_\ell(\theta)=-[y_\ell\log s_\ell+(1-y_\ell)\log(1-s_\ell)]$, where $s_\ell$ is the score of row $\ell$ and $\theta$ collects the network parameters, over mini-batches of 512 rows for 60 epochs; 20\% of the training instances are held out, and the epoch with the lowest held-out loss is kept. One scorer is trained per problem and number of objectives, using instances from all five training sizes together. The scorers for the knapsack and the TSP differ only in the instance generator and the associated scaling (the scale $S$ and the size normalization). On held-out training instances, the scorers reach an area under the receiver operating characteristic curve (AUC) of 0.93 (KP, $p=2$), 0.84 ($p=3$), 0.91 (TSP, $p=2$) and 0.84 ($p=3$).

\paragraph{Calibration.} After training, the stopping threshold $\tau$ is calibrated on separate validation instances. Because the scores do not depend on $\tau$, all runs follow the same order, and a run with threshold $\tau$ coincides with the complete run ($\tau=0$) up to the first iteration at which the highest score among the open stages falls below $\tau$, so one complete run per instance gives the solves and the recall for every $\tau$.
A larger threshold stops the same run earlier, so, on every instance, both the number of solves and the recall are nonincreasing in $\tau$.
SSA is run once with $\tau=0$ on 40 validation instances per problem and number of objectives. These are different from all training instances. For every $\tau$ in the grid $\{0,0.02,\ldots,0.98\}$, we compute the 10th percentile $\operatorname{P}_{10}$ of the recalls of the 40 instances and choose as $\tau^*$ the largest threshold for which at least nine in ten validation instances retain at least 80\% of their ESN points: 
\begin{equation}
\tau^*=\max\big\{\tau\in\{0,0.02,\ldots,0.98\}:\ \operatorname{P}_{10}\big(\text{recall}_\tau\big)\geq 0.8\big\}.
\label{eq:tau_calibration}
\end{equation}

By this monotonicity, the thresholds that satisfy~\eqref{eq:tau_calibration} form an initial segment of the grid, and the largest of them also minimizes the mean number of solves on the validation instances. Rule~\eqref{eq:tau_calibration} is therefore the sample average approximation of~\eqref{eq:policy} over the family of threshold rules.
We target a recall level rather than a gap tolerance because a decision maker is primarily interested in the number of distinct trade-offs, and absolute thresholds on the room or the area of a stage do not yield the same recall across instances, as shown in Appendix~\ref{sec:ablation}. Figure~\ref{fig:calibration} in Appendix~\ref{app:calibration} shows the recall and the share of solves for every $\tau$ on the grid. One threshold is chosen per problem and number of objectives and is used for all instance sizes. Table~\ref{tab:ssa_parameters} summarizes the parameters of SSA. 
\begin{table}
\centering
\caption{Parameters of SSA.}
\label{tab:ssa_parameters}
\begin{tabular}{lll}
\toprule
\textbf{Parameter} & \textbf{Knapsack} & \textbf{TSP} \\
\midrule
Training sizes $n$ & $50,75,100,150,200$ & $5,10,15,25,30$ \\
Instance scale $S$ & $\max_q\sum_j c_{qj}$ & $n\max_{q,i,j}d_{qij}$ \\
$N_{\mathrm{ref}}$ (size feature) & $200$ & $30$ \\
Learning rate & $2\cdot10^{-3}$ & $2\cdot10^{-3}$ \\
Batch size, epochs & $512$, $60$ & $512$, $60$ \\
Threshold $\tau^*$ & 0.36 $(p=2)$, 0.36 $(p=3)$ & 0.18 $(p=2)$, 0.22 $(p=3)$ \\
\bottomrule
\end{tabular}
\end{table}

In preliminary experiments, reinforcement-learning policies trained with Proximal Policy Optimization that select weights from a fixed simplex grid did not match SSA: the grid cannot reach small regions of the weight space, and the policies did not learn when to stop. Additional details on the PPO framework and numerical results are presented in Appendix~\ref{sec:drl}.

\section{Benchmark Algorithms}
\label{sec:benchmark}
SSA is compared with the exact algorithms and with three heuristics. The ESN set computed by the exact algorithm serves as the reference set for all metrics. All methods solve the weighted-sum problems with the same solver and settings, so they differ only in which weight vectors they solve, in which order, and when they stop.

\subsection{Exact Algorithms}
We write E for the exact algorithm used for each number of objectives: CAN for $p=2$ and ExA for $p=3$.

\paragraph{CAN / dichotomic search ($p=2$).}
The dichotomic search \citep{Cohon1978, Aneja1979} identifies all ESN points of a bi-objective integer program by repeated weighted-sum solves. It first solves the weights $(1-\varepsilon,\varepsilon)$ and $(\varepsilon,1-\varepsilon)$, $\varepsilon=10^{-6}$, 
which approximate lexicographic optimization and give the two extreme points of the frontier. For each pair of adjacent known points, it solves the weighted-sum problem whose weight vector is normal to the segment between them. If the solution lies strictly beyond the segment, it is a new supported nondominated point, and the segment is split into two segments that are searched in turn; otherwise, the segment is part of the supported frontier and is closed.
In our implementation, a new point that lies on the segment (supported but not extreme) also splits it, which explains why CAN is able to use more than $2m-1$ solves in Table~\ref{tab:overall_results}. The search ends when no segment is open.

\paragraph{ExA ($p=3$).} 
\citet{Ozpeynirci2010} generalizes the dichotomic search idea to any number of objectives. A stage $R=\{\bm{r}^1,\ldots,\bm{r}^p\}$ is a set of $p$ points. The first stage consists of the $p$ dummy points $\bm{m}^q=M\bm{e}^q$, $q=1,\ldots,p$, where $\bm{e}^q$ is the $q$$^{\text{th}}$ unit vector, and $M$ is large enough that $\bm{m}^q$ is better than every feasible point in objective $q$ ($M=10^5S$, where $S$ bounds the absolute value of every objective). For each stage, the weighted-sum problem is solved with the normal vector of the hyperplane through the points of the stage as its weight vector. If the solution $\bm{r}^*$ belongs to $R$, $R$ defines a facet of the supported frontier; otherwise, $\bm{r}^*$  replaces each point of $R$ in turn, creating up to $p$ new stages. A stage that was already processed is not created again. If the weight vector of a stage has a non-positive component, the most recently found point not in $R$ is used as $\bm{r}^*$ without a solve. The search ends when no stage is open. 
Our implementation uses the improved configuration of ExA, which has three features. (i)~It records pairs of points that cannot lie on a common nondominated facet and postpones every stage that contains such a pair until all other stages have been processed; it then searches for points that eliminate postponed stages and processes only the postponed stages that remain. (ii)~Before a stage is solved, the known point with the largest weighted-sum value for the stage's weight vector is determined (precalculation); if this point is not in $R$, it is used as $\bm{r}^*$ without a solve. (iii)~Stages are selected depth-first.

\subsection{Heuristic Algorithms}
\paragraph{Uniform heuristic (H, $p\geq2$).}
Given a budget of solves, H first solves the $p$ extreme weight vectors $\bm e^q$, which put all the weight on one objective. The remaining weights are taken from the smallest evenly spaced grid on the simplex with at least as many points as the budget and are chosen one at a time, each maximizing its Euclidean distance to the set of weight vectors already chosen.

\paragraph{Bisection heuristic (HB, $p\geq2$).}
HB solves weight vectors from coarse to fine grids. It first solves the extreme weights, then their midpoints, then the quarter points, and so on, halving the spacing at each level and spreading the new weights evenly over the weight space. Level $\ell$ adds the unsolved points of the simplex grid with spacing $2^{-\ell}$, up to 2500 points. It stops once a target number of ESN points is found or a budget of solves is exhausted.

\paragraph{Area heuristic (A, $p\geq2$).}
The area heuristic runs the same convex-hull search as SSA (Section~\ref{sec:ssa}), but always solves the open facet with the largest area ($p=3$) or the longest open segment ($p=2$) next, and never stops early. We include this heuristic because the size of a stage is the most important input to SSA's scorer for $p=3$ and the second most important input, after depth, for $p=2$, as measured by 
permutation importance, that is, the drop in the scorer's AUC when the values of the feature are randomly permuted across stages.
It therefore tests whether ordering stages by size alone suffices, or whether SSA gains from combining size with its other features.

\section{Experimental Results}
\label{sec:result}
Table~\ref{tab:overall_results} compares SSA, run with the calibrated threshold $\tau^*$, with the exact algorithm E and the uniform heuristic H on 10 test instances for each training size. 
H is given $m_E$ weights, as many as the instance has ESN points; this number is unknown in practice and smaller than the number of solves of SSA, so the methods are compared at equal budgets in Section~\ref{sec:fixed_budget}. 
All experiments were run on an Apple MacBook Pro with an Apple M4 Pro chip (12-core CPU) and 24GB of unified memory. SSA and the benchmarks are implemented in Python~3.13.7. The weighted-sum problems are solved with Gurobi~13.0.2 using one thread and a relative MIP gap of $10^{-6}$; a returned point is considered to lie beyond a stage if its weighted-sum value exceeds that of the stage's hyperplane by more than $10^{-6}$. With these settings, complete SSA ($\tau=0$) and E returned the same ESN sets on all instances. The scorer is trained with PyTorch~2.10. All reported times are wall-clock times. Training and calibrating all four scorers took about 2 hours in total. The code is publicly available on GitHub: \url{https://github.com/taniya-0/accelerated-weighted-sum/}.

\paragraph{Metrics.}
For instance $i$, let $Y_E^i$ be the reference ESN set computed by E, $O^i$ the set of points a method reports, $m_i=|O^i\cap Y_E^i|$ the number of true reference points it reports, $k_i$ its number of Gurobi solves, and $t_i$ its wall-clock time in seconds. Over the $N=10$ instances of a size, we calculate
\begin{equation*}
\text{Recall}=\frac{\sum m_i}{\sum |Y_E^i|},\;\;
\text{Precision}=\frac{\sum m_i}{\sum |O^i|},\;\;
\text{SP-ratio}=\frac{\sum k_i}{\sum m_i},\;\;
t\text{-ratio}=\frac{\sum t_i}{\sum t_{E,i}},\;\;
\text{TPP}=10^3\frac{\sum t_i}{\sum m_i},
\end{equation*}
where all sums run over the $N$ instances of a size. We also report the mean number of solves $k$ and the mean time $t$ per instance. TPP is the time per ESN point found in milliseconds. A reported point that is not a reference point (a spurious point) counts in neither $m$ nor the recall and only lowers the precision. To measure how well the points found cover the frontier, we use the hypervolume gap $100\,(1-\mathrm{HV}_i/\mathrm{HV}_i^*)$ (\%), where $\mathrm{HV}_i$ is the hypervolume of the reference points found and $\mathrm{HV}_i^*$ that of $Y_E^i$, and it is averaged over instances. The hypervolume is measured from the reference point whose $q^\text{th}$ component is $\min_{\bm y\in Y_{\mathrm E}^i}y_q-1$.

\begin{table}[!ht]
\centering
\caption{Comparison of SSA, the Exact Algorithm E, and the Uniform Heuristic H.}
\label{tab:overall_results}
\scriptsize\setlength{\tabcolsep}{3pt}
\begin{tabular}{@{}r|rrr|rr|rrr|rrr|rr|rrr@{}}
\toprule
 & \multicolumn{3}{c|}{$m$} & \multicolumn{2}{c|}{Recall (\%)} & \multicolumn{3}{c|}{$k$} & \multicolumn{3}{c|}{SP-ratio} & \multicolumn{2}{c|}{$t$-ratio} & \multicolumn{3}{c}{TPP (ms)} \\
\cmidrule(lr){2-4}\cmidrule(lr){5-6}\cmidrule(lr){7-9}\cmidrule(lr){10-12}\cmidrule(lr){13-14}\cmidrule(lr){15-17}
$n$ & SSA & E & H & SSA & H & SSA & E & H & SSA & E & H & SSA & H & SSA & E & H \\
\midrule
\multicolumn{17}{@{}l}{\textit{Knapsack, $p=2$}} \\
50 & 8.3 & 9.3 & 6.8 & \textbf{89.2} & 73.1 & 10.5 & 17.6 & 9.3 & \textbf{1.27} & 1.89 & 1.37 & 0.710 & 0.483 & 0.38 & 0.48 & \textbf{0.32} \\
75 & 11.2 & 12.6 & 8.9 & \textbf{88.9} & 70.6 & 14.0 & 24.2 & 12.6 & \textbf{1.25} & 1.92 & 1.42 & 0.567 & 0.501 & \textbf{0.54} & 0.85 & 0.60 \\
100 & 15.0 & 16.5 & 12.1 & \textbf{90.9} & 73.3 & 17.7 & 32.8 & 16.5 & \textbf{1.18} & 1.99 & 1.36 & 0.586 & 0.484 & \textbf{0.91} & 1.41 & 0.93 \\
150 & 19.5 & 21.6 & 15.8 & \textbf{90.3} & 73.1 & 24.3 & 43.2 & 21.6 & \textbf{1.25} & 2.00 & 1.37 & 0.605 & 0.498 & \textbf{1.24} & 1.85 & 1.26 \\
200 & 25.4 & 28.5 & 21.1 & \textbf{89.1} & 74.0 & 29.7 & 57.4 & 28.5 & \textbf{1.17} & 2.01 & 1.35 & 0.549 & 0.493 & \textbf{1.36} & 2.21 & 1.47 \\
\midrule
\multicolumn{17}{@{}l}{\textit{Knapsack, $p=3$}} \\
50 & 36.2 & 40.9 & 20.9 & \textbf{88.5} & 51.1 & 61.7 & 125.6 & 40.9 & \textbf{1.70} & 3.07 & 1.96 & 0.538 & 0.278 & 0.53 & 0.87 & \textbf{0.47} \\
75 & 71.8 & 83.8 & 43.9 & \textbf{85.7} & 52.4 & 108.9 & 256.8 & 83.8 & \textbf{1.52} & 3.06 & 1.91 & 0.329 & 0.219 & \textbf{0.78} & 2.02 & 0.85 \\
100 & 90.4 & 107.2 & 56.4 & \textbf{84.3} & 52.6 & 137.0 & 328.3 & 107.2 & \textbf{1.52} & 3.06 & 1.90 & 0.377 & 0.237 & \textbf{1.41} & 3.15 & 1.42 \\
150 & 206.7 & 234.4 & 120.3 & \textbf{88.2} & 51.3 & 332.0 & 716.9 & 234.4 & \textbf{1.61} & 3.06 & 1.95 & 0.299 & 0.172 & 1.78 & 5.26 & \textbf{1.76} \\
200 & 360.1 & 429.9 & 218.8 & \textbf{83.8} & 50.9 & 535.4 & 1316.8 & 429.9 & \textbf{1.49} & 3.06 & 1.96 & 0.143 & 0.092 & \textbf{2.17} & 12.68 & 2.28 \\
\midrule
\multicolumn{17}{@{}l}{\textit{TSP, $p=2$}} \\
5 & 3.0 & 3.0 & 2.6 & \textbf{100.0} & 86.7 & 4.2 & 5.0 & 3.0 & 1.40 & 1.67 & \textbf{1.15} & 0.890 & 0.598 & 0.31 & 0.35 & \textbf{0.24} \\
10 & 6.5 & 6.7 & 5.4 & \textbf{97.0} & 80.6 & 8.5 & 12.4 & 6.7 & 1.31 & 1.85 & \textbf{1.24} & 0.757 & 0.499 & 0.70 & 0.90 & \textbf{0.56} \\
15 & 10.0 & 10.2 & 7.4 & \textbf{98.0} & 72.5 & 14.1 & 19.4 & 10.2 & 1.41 & 1.90 & \textbf{1.38} & 0.755 & 0.427 & 1.37 & 1.77 & \textbf{1.04} \\
25 & 18.9 & 19.2 & 12.8 & \textbf{98.4} & 66.7 & 27.5 & 37.4 & 19.2 & \textbf{1.46} & 1.95 & 1.50 & 0.743 & 0.423 & 6.64 & 8.80 & \textbf{5.59} \\
30 & 24.9 & 26.6 & 16.7 & \textbf{93.6} & 62.8 & 35.5 & 52.4 & 26.6 & \textbf{1.43} & 1.97 & 1.59 & 0.676 & 0.403 & 9.22 & 12.78 & \textbf{8.20} \\
\midrule
\multicolumn{17}{@{}l}{\textit{TSP, $p=3$}} \\
5 & 4.5 & 4.6 & 3.4 & \textbf{97.8} & 73.9 & 8.1 & 14.8 & 4.6 & 1.80 & 3.22 & \textbf{1.35} & 0.718 & 0.379 & 0.43 & 0.59 & \textbf{0.30} \\
10 & 21.5 & 23.6 & 13.4 & \textbf{91.1} & 56.8 & 36.2 & 74.1 & 23.6 & \textbf{1.68} & 3.14 & 1.76 & 0.532 & 0.260 & 0.96 & 1.65 & \textbf{0.76} \\
15 & 58.0 & 61.7 & 32.8 & \textbf{94.0} & 53.2 & 108.6 & 195.2 & 61.7 & \textbf{1.87} & 3.16 & 1.88 & 0.548 & 0.205 & 2.14 & 3.67 & \textbf{1.42} \\
25 & 202.9 & 223.5 & 110.0 & \textbf{90.8} & 49.2 & 360.5 & 731.1 & 223.5 & \textbf{1.78} & 3.27 & 2.03 & 0.465 & 0.175 & 10.13 & 19.78 & \textbf{7.03} \\
30 & 305.6 & 322.8 & 161.8 & \textbf{94.7} & 50.1 & 597.0 & 1053.5 & 322.8 & \textbf{1.95} & 3.26 & 2.00 & 0.499 & 0.176 & 16.39 & 31.09 & \textbf{10.94} \\
\bottomrule
\end{tabular}
\end{table}

\paragraph{Recall and quality.}
In every setting, SSA finds at least 83.8\% of the ESN points on the knapsack and at least 90.8\% on the TSP. The threshold was calibrated so that at least 90\% of the validation instances reach a recall of 80\%. On the test instances, this share is 92\% (KP, $p=2$), 88\% (KP, $p=3$; one instance short of the 90\% target), 100\% (TSP, $p=2$), and 98\% (TSP, $p=3$), so the calibration target is met for three of the four problems and narrowly missed by one instance for the knapsack with $p=3$. For SSA, precision is 100.0\% in 19 of the 20 settings and 99.9\% in the remaining one (TSP, $p=3$, $n=25$). For H, it ranges from 98.4\% to 100.0\%, and is below 100.0\% in four settings. Thus, nearly every point reported by either method is an ESN point as expected from Remark~\ref{rem:precision}. The uniform heuristic, although it solves as many weights as the instance has ESN points, finds only 63-87\% ($p=2$) and 49-74\% ($p=3$) of them, because many of its weights fall into the same region of the weight space. SSA's SP-ratio is 1.17-1.27 (KP, $p=2$), 1.49-1.70 (KP, $p=3$), 1.31-1.46 (TSP, $p=2$) and 1.68-1.95 (TSP, $p=3$), against about 2 for CAN and 3 for ExA. The SP-ratio of H is the inverse of its recall, because H solves exactly $m_E$ weight vectors, and is higher than that of SSA in all settings except for TSP with $p=2$ $n\le15$ and TSP with $p=3$ $n=5$. 

\paragraph{Compute time.}
The mean time per instance spans four orders of magnitude across the settings, from 0.9\,ms (SSA), 1.0\,ms (E) and 0.6\,ms (H) on TSP with $p=2$, $n=5$, to 5.01s (SSA), 10.04s (E) and 1.77s (H) on TSP with $p=3$, $n=30$. The $t$-ratio divides a method's total time by that of E on the same instances. On knapsack with $p=3$ and $n=200$, SSA needs 0.78s against 5.45s for E. SSA is faster than E for every size, as indicated by its $t$-ratio, which is 0.55-0.71 (knapsack, $p=2$), 0.14-0.54 (knapsack, $p=3$), 0.68-0.89 (TSP, $p=2$), and 0.47-0.72 (TSP, $p=3$). H has the lowest $t$-ratio in every setting (0.09-0.60), because it solves fewer weighted-sum problems than SSA, but it also finds far fewer ESN points. TPP accounts for this difference. SSA's TPP is lower than E's in every setting, by a factor of 1.1 (TSP, $p=2$, $n=5$) to 5.8 (knapsack, $p=3$, $n=200$). H's TPP is lower than SSA's in 13 of the 20 settings. Per point found, SSA and H thus cost about the same, while SSA finds substantially more of the ESN set.

To separate the solves saved from implementation effects, Table~\ref{tab:timing} in Appendix~\ref{app:timing} splits the time per solve into the time spent in Gurobi and the time spent in the algorithm itself, for E, for SSA, and for SSA with $\tau=0$. The Gurobi time per solve is nearly the same for the three methods. The time outside Gurobi is similar for $p=2$ and for small instances, but for E it grows with $n$ when $p=3$. 
Relative to the complete run ($\tau=0$), SSA with $\tau^*$ needs 44-60\% of the time on the knapsack and 53-84\% on the TSP, which reflects the solves it saves. The lower ratios against E on large three-objective instances (0.15 for the knapsack with $n=200$) also include the overhead of the implementation of E outside the optimization solver.

\begin{figure}[!ht]
    \centering
    \begin{subfigure}[b]{0.3\textwidth}
        \centering
        \includegraphics[width=\textwidth]{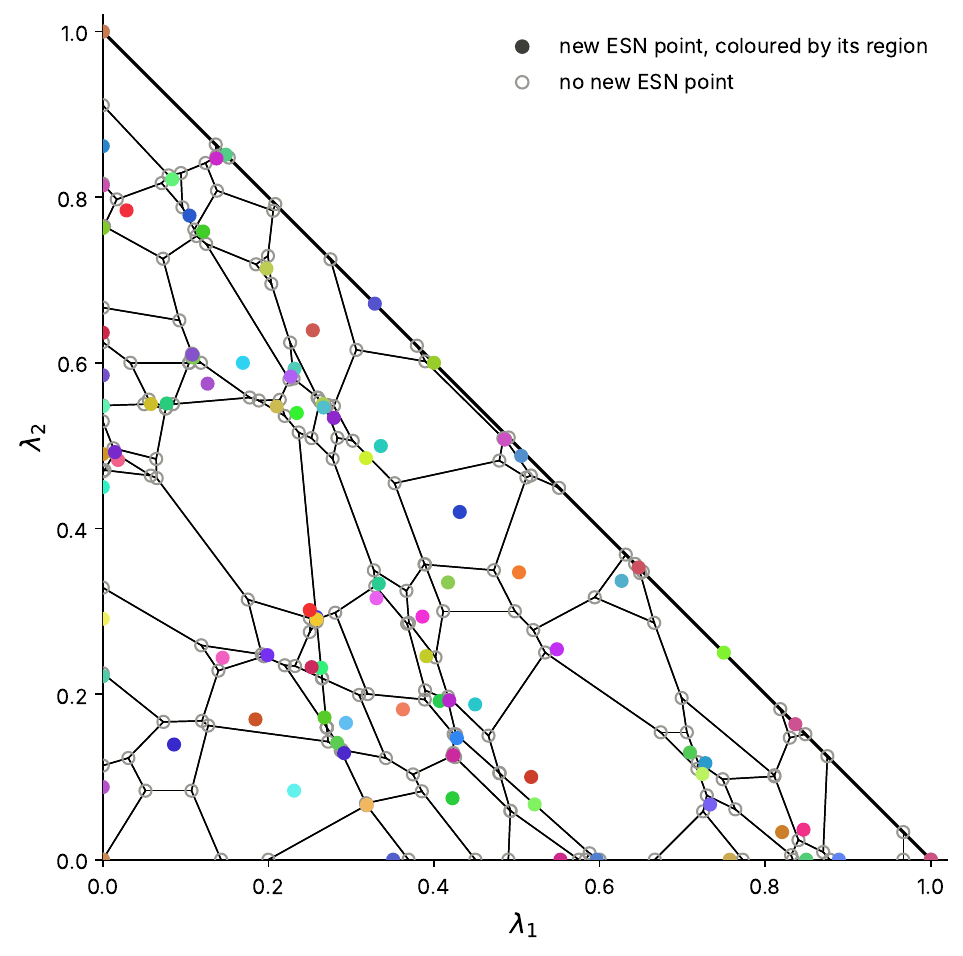}
        \caption{ExA}
        \label{fig:sub1}
    \end{subfigure}
    \hfill
    \begin{subfigure}[b]{0.3\textwidth}
        \centering
        \includegraphics[width=\textwidth]{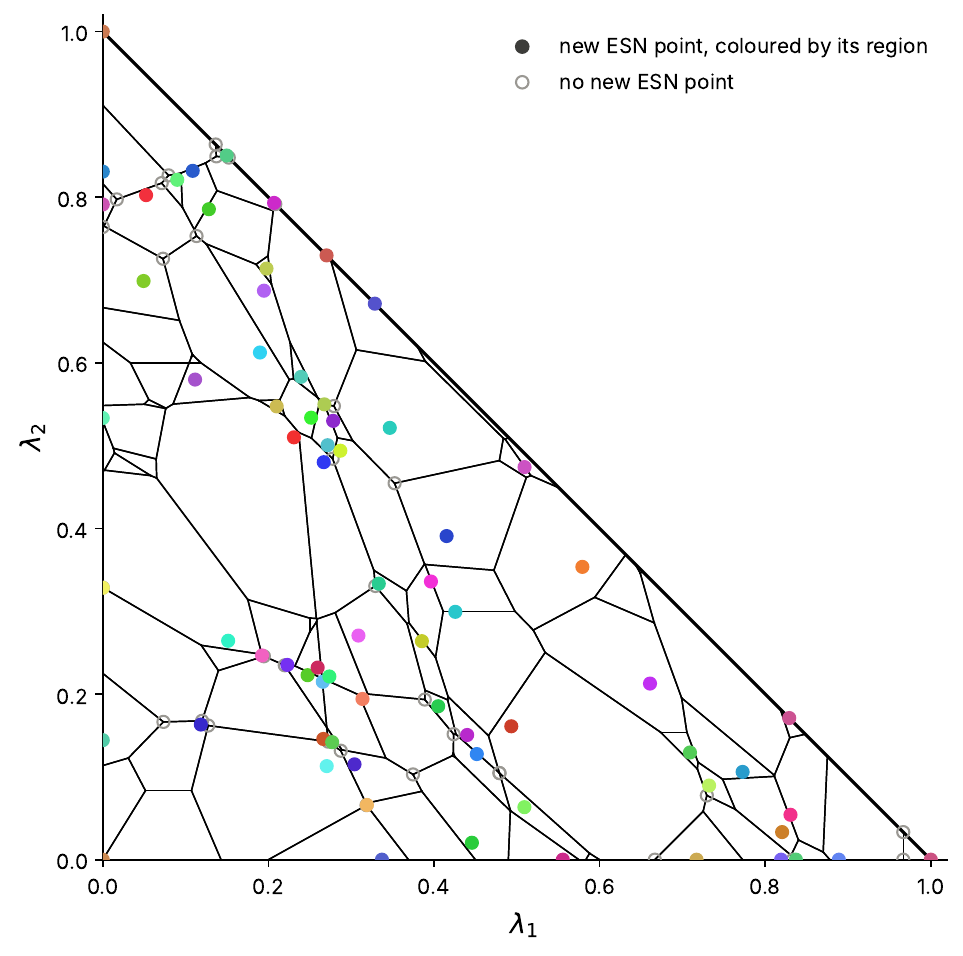}
        \caption{SSA}
        \label{fig:sub2}
    \end{subfigure}
    \hfill
    \begin{subfigure}[b]{0.3\textwidth}
        \centering
        \includegraphics[width=\textwidth]{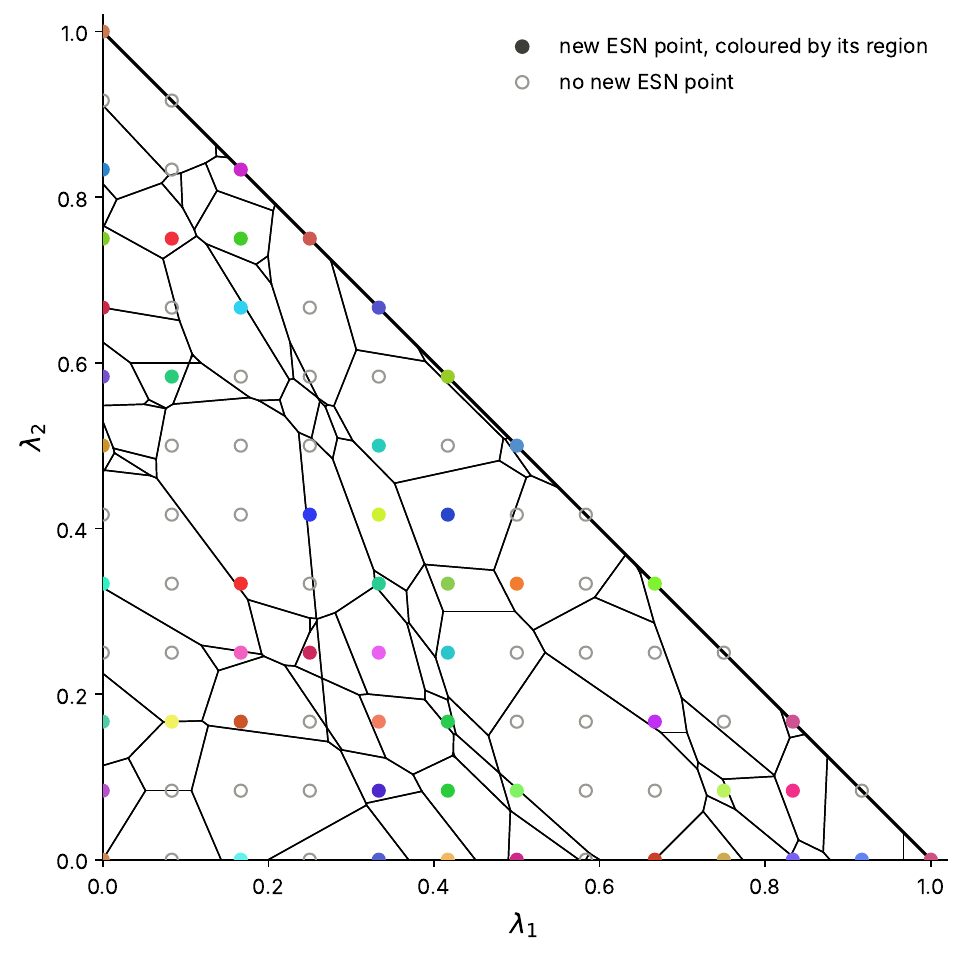}
        \caption{Uniform Heuristic}
        \label{fig:sub3}
    \end{subfigure}
    \caption{Weights solved by ExA, SSA and H on one knapsack instance ($p=3$, $n=100$). ExA: 278 solves, 91 of 91 ESN points; SSA: 105 solves, 72 of 91; H: 91 solves, 52 of 91.}
    \label{fig:weightspaceks}
\end{figure}

Figure~\ref{fig:weightspaceks} shows the weights solved by ExA, SSA, and H on one knapsack instance ($p=3$, $n=100$), drawn on the weight-space decomposition. Each polygon contains the weights for which one ESN point is optimal. Filled dots are solves that returned a new ESN point, and hollow circles are solves that returned nothing new. A vertex where three or more polygons meet is the weight of a stage of the final hull. ExA solves these weights to prove that no further point exists, so these solves return known points. SSA, stopped by $\tau^*$, makes fewer such solves, at the cost of missing some ESN points whose regions in the weight spaces are small. The weights of H are spread evenly, so several fall into the same large polygon, and small polygons are missed.

Appendix~\ref{sec:ablation} varies the order and the stopping rule of SSA separately, using the learned score, the room, or the area of a stage, each with a threshold calibrated by~\eqref{eq:tau_calibration}. The results show that the learned order matters mainly for the knapsack with $p=3$, and the learned stop meets its recall target more consistently. On the TSP, simple area-based rules are competitive at the calibrated thresholds.
\subsection{Distribution-Shift Evaluation}
\label{sec:ood_eval}
To examine whether the learned strategy generalizes beyond the training distribution, SSA's scorer is evaluated on instances drawn from several shifted distributions. We first change the value distribution: uniform distributions that are wider, narrower or shifted relative to the training range, and normal distributions such as $\mathcal N(80,8^2)$ as shown in Table~\ref{tab:ood_scenarios}. For knapsack, both $c_{qj}$ and $w_j$, and for TSP, all $p$ coordinate sets are drawn from the indicated distribution. Additionally, random (the training distribution), clustered (C), and random-clustered (RC) instances are used for evaluation, in order to test robustness to the spatial structure of the data. The number of items or cities is the same as in the other experiments, with 10 instances per size and problem. Let $G$ be the grid of possible values $\{0,\dots,999\}$ for TSP city coordinates and $\{60,\dots,100\}$ for knapsack profits and item weights, and $\delta>0$ a decay parameter. For C, the number of clusters is drawn as $V\sim\mathcal{U}\{3,\dots,8\}$, and $V$ seeds $\bm{g}_1,\dots,\bm{g}_V$ are placed uniformly at random on $G$. The seeds are included among the $n$ values. Each remaining value is a candidate $\bm{g}$ drawn uniformly from $G$ and accepted with probability $\min\bigl\{1,\ \sum_{v=1}^{V}\exp\bigl(-\lVert \bm{g}-\bm{g}_v\rVert_2/\delta\bigr)\bigr\}$, until $n$ values are placed, so the density decays exponentially with the distance to the nearest seed. For RC, $\lfloor n/2\rfloor$ values are drawn uniformly as in the training distribution and the other $\lceil n/2\rceil$ with the clustered procedure. For the TSP, the city locations of every objective are placed with $\delta=40$, and for the knapsack, every profit vector and the item-weight vector are placed with $\delta=2$. In both problems, each objective and each knapsack weight has its own number of clusters and seeds, so the objectives remain independent, as in the training data. SSA runs with the calibrated $\tau^*$, and Table~\ref{tab:ood_scenarios} reports recall, SP-ratio, and HV gap, averaged over all sizes.

\begin{table}[!ht]
\centering
\caption{SSA Under Distribution Shift.}
\label{tab:ood_scenarios}
\scriptsize\setlength{\tabcolsep}{2.5pt}
\begin{tabular}{@{}lrrr|rrr|lrrr|rrr@{}}
\toprule
\multicolumn{7}{c|}{\textbf{Knapsack}} & \multicolumn{7}{c}{\textbf{TSP}} \\
\cmidrule(r{6pt}){1-7}\cmidrule{8-14}
 & \multicolumn{3}{c|}{$p=2$} & \multicolumn{3}{c|}{$p=3$} & & \multicolumn{3}{c|}{$p=2$} & \multicolumn{3}{c}{$p=3$} \\
\cmidrule(lr){2-4}\cmidrule(lr{6pt}){5-7}\cmidrule(lr){9-11}\cmidrule(l){12-14}
Distribution & Rec. & SP & Gap & Rec. & SP & Gap & Distribution & Rec. & SP & Gap & Rec. & SP & Gap \\
\midrule
$\mathcal{U}\{60,\dots,100\}$ (ID) & 89.7 & 1.21 & 0.17 & 86.7 & 1.56 & 0.27 & $\mathcal{U}\{0,\dots,999\}$ (ID)   & 95.0 & 1.43 & 0.17 & 93.5 & 1.88 & 1.45 \\
$\mathcal{U}\{40,\dots,80\}$       & 93.2 & 1.29 & 0.12 & 96.0 & 2.00 & 0.06 & $\mathcal{U}\{0,\dots,499\}$        & 96.5 & 1.43 & 2.03 & 92.5 & 1.82 & 0.13 \\
$\mathcal{U}\{80,\dots,120\}$      & 84.7 & 1.15 & 0.38 & 72.4 & 1.32 & 0.67 & $\mathcal{U}\{0,\dots,1499\}$       & 97.0 & 1.42 & 0.12 & 93.1 & 1.88 & 0.34 \\
$\mathcal{U}\{40,\dots,120\}$      & 96.5 & 1.39 & 0.04 & 99.3 & 2.51 & 0.01 & $\mathcal{U}\{250,\dots,749\}$      & 95.2 & 1.43 & 0.06 & 92.8 & 1.84 & 0.12 \\
$\mathcal{N}(80,8^2)_{[60,100]}$   & 75.2 & 1.09 & 0.88 & 51.2 & 1.13 & 1.84 & $\mathcal{N}(500,150^2)_{[0,999]}$  & 93.6 & 1.36 & 0.08 & 83.1 & 1.51 & 1.00 \\
$\mathcal{N}(80,15^2)_{[40,120]}$  & 90.5 & 1.23 & 0.22 & 92.9 & 1.82 & 0.11 & $\mathcal{N}(500,300^2)_{[0,1499]}$ & 92.6 & 1.36 & 0.19 & 84.7 & 1.57 & 0.71 \\
Random-clustered (RC)              & 88.1 & 1.20 & 0.29 & 82.3 & 1.45 & 0.39 & Random-clustered (RC)               & 93.7 & 1.38 & 0.06 & 91.9 & 1.81 & 0.22 \\
Clustered (C)                      & 85.9 & 1.15 & 0.40 & 69.4 & 1.34 & 0.93 & Clustered (C)                       & 91.1 & 1.35 & 1.92 & 89.4 & 1.87 & 0.09 \\
\bottomrule
\end{tabular}
\end{table}

Under distribution shift, recall depends on the instance data. 
On the TSP, normally distributed (centrally concentrated) cities reduce the recall for $p=3$ from 93.5\% to 83.1--84.7\%, whereas the uniform scenarios barely change it: distances are invariant to shifts and scale with the coordinates, and all features are divided by $S$, so these scenarios are, up to integer rounding, rescaled copies of the training distribution.
In the knapsack, distributions narrower than or shifted above the training distribution reduce recall. For $\mathcal{N}(80,8^2)$, it falls from 89.7\% to 75.2\% ($p=2$) and from 86.7\% to 51.2\% ($p=3$). Wider or lower-valued distributions raise it, up to 96.5\% and 99.3\% for $\mathcal{U}\{40,\dots,120\}$. The SP-ratio also follows the same trend, and the points found have an HV gap of at most 2.1\% across all scenarios. On the TSP, clustering costs SSA at most 4.1 percentage points of recall ($p=3$). On the knapsack, RC costs little for $p=2$ (88.1\% vs 89.7\%) and 4.4 percentage points for $p=3$, but fully clustered items lower the recall to 85.9\% ($p=2$) and 69.4\% ($p=3$). The loss is consistent with an earlier stop, since the SP-ratio of SSA also falls (1.34 vs 1.56 for $p=3$). For the knapsack, recall under the uniform and normal distributions increases with the relative spread of the values. For the TSP, shifting the coordinates leaves the distances unchanged.

\subsection{Fixed-Target Evaluation}
\label{sec:fixed_target}
The fixed-target experiment measures how many solves each method needs to find $Q$ ESN points, and the HV gap of these points. The experiment uses 10 instances per training size and sizes unseen during training ($^\dagger$). For each size, $Q=\max\{2,\lfloor0.75\,\bar m_E\rfloor\}$, where $\bar m_E$ is the mean number of ESN points of the instances of that size. An instance that has fewer than $Q$ ESN points is excluded for all methods, so that every method is tested on the same instances. SSA is run with $\tau=0$, since this experiment evaluates the order of the solves and the stopping rule could end the search before $Q$ points are found. Every method stops as soon as it has found $Q$ ESN points. 
Table~\ref{tab:fixed_target} reports the number of solves and HV gap, averaged over the instances.

\begin{table}[!ht]
\centering
\caption{Fixed Target of $Q$ ESN Points.}
\label{tab:fixed_target}
\scriptsize\setlength{\tabcolsep}{2.2pt}
\begin{tabular}{@{}rrrrrr|rrrr|rrrrrr|rrrr@{}}
\toprule
\multicolumn{10}{c|}{\textbf{Knapsack}} & \multicolumn{10}{c}{\textbf{TSP}} \\
\cmidrule(r{8pt}){1-10}\cmidrule{11-20}
 & & \multicolumn{4}{c|}{Solves to $Q$} & \multicolumn{4}{c|}{HV gap (\%)} & & & \multicolumn{4}{c|}{Solves to $Q$} & \multicolumn{4}{c}{HV gap (\%)} \\
\cmidrule(lr){3-6}\cmidrule(lr{8pt}){7-10}\cmidrule(lr){13-16}\cmidrule(l){17-20}
$n$ & $Q$ & E & HB & A & SSA & E & HB & A & SSA & $n$ & $Q$ & E & HB & A & SSA & E & HB & A & SSA \\
\midrule
\multicolumn{10}{l}{\textit{$p=2$}} & \multicolumn{10}{l}{\textit{$p=2$}} \\
50 & 5 & 6 & 7 & \textbf{5} & \textbf{5} & 12.07 & 8.22 & \textbf{6.94} & 7.22 & 5 & 2 & \textbf{2} & \textbf{2} & \textbf{2} & \textbf{2} & \textbf{65.93} & \textbf{65.93} & \textbf{65.93} & \textbf{65.93} \\
65$^\dagger$ & 8 & 12 & 13 & 9 & \textbf{8} & 4.13 & 2.23 & 1.89 & \textbf{1.77} & 8$^\dagger$ & 3 & \textbf{3} & \textbf{3} & \textbf{3} & \textbf{3} & \textbf{23.14} & 29.03 & \textbf{23.14} & \textbf{23.14} \\
75 & 8 & 12 & 18 & \textbf{9} & \textbf{9} & 7.44 & 2.98 & 2.50 & \textbf{2.10} & 10 & 4 & \textbf{4} & 6 & \textbf{4} & \textbf{4} & 14.31 & 13.04 & 12.61 & \textbf{11.15} \\
90$^\dagger$ & 10 & 16 & 20 & \textbf{11} & \textbf{11} & 5.13 & 2.79 & 1.55 & \textbf{1.45} & 13$^\dagger$ & 6 & 8 & 8 & \textbf{6} & \textbf{6} & 7.73 & 6.19 & 3.94 & \textbf{3.78} \\
100 & 11 & 18 & 14 & 12 & \textbf{11} & 6.75 & 2.26 & 1.51 & \textbf{1.15} & 15 & 7 & 10 & 9 & \textbf{7} & \textbf{7} & 12.16 & 5.18 & 2.76 & \textbf{2.36} \\
125$^\dagger$ & 14 & 24 & 21 & 15 & \textbf{14} & 3.95 & 1.49 & 0.77 & \textbf{0.68} & 20$^\dagger$ & 11 & 18 & 27 & 12 & \textbf{11} & 3.00 & 2.18 & \textbf{1.01} & 1.04 \\
150 & 17 & 30 & 28 & \textbf{18} & \textbf{18} & 3.66 & 0.93 & 0.62 & \textbf{0.55} & 25 & 14 & 24 & 19 & 15 & \textbf{14} & 2.59 & 1.56 & \textbf{0.73} & 1.00 \\
175$^\dagger$ & 20 & 36 & 33 & 22 & \textbf{21} & 1.81 & 0.83 & 0.51 & \textbf{0.42} & 28$^\dagger$ & 16 & 28 & 31 & \textbf{17} & \textbf{17} & 4.25 & 1.45 & \textbf{0.59} & 0.69 \\
200 & 20 & 36 & 36 & 23 & \textbf{21} & 2.18 & 0.93 & 0.48 & \textbf{0.42} & 30 & 19 & 34 & 50 & 21 & \textbf{20} & 2.38 & 1.12 & \textbf{0.43} & 0.50 \\
\midrule
\multicolumn{10}{l}{\textit{$p=3$}} & \multicolumn{10}{l}{\textit{$p=3$}} \\
50 & 26 & 69 & 148 & 48 & \textbf{34} & 4.74 & 3.28 & 4.59 & \textbf{1.77} & 5 & 3 & 5 & \textbf{3} & 4 & 4 & \textbf{12.21} & 31.01 & 19.21 & 22.79 \\
65$^\dagger$ & 45 & 125 & 519 & 85 & \textbf{61} & 4.24 & 1.78 & 1.80 & \textbf{1.15} & 8$^\dagger$ & 12 & 28 & 38 & 19 & \textbf{14} & 10.33 & 10.74 & 13.56 & \textbf{5.39} \\
75 & 60 & 168 & 272 & 108 & \textbf{79} & 4.57 & 1.77 & 1.26 & \textbf{0.99} & 10 & 16 & 40 & 28 & 28 & \textbf{19} & 5.94 & 5.23 & 10.04 & \textbf{2.71} \\
90$^\dagger$ & 83 & 232 & 419 & 145 & \textbf{112} & 2.36 & 1.74 & 1.01 & \textbf{0.90} & 13$^\dagger$ & 38 & 104 & 360 & 71 & \textbf{50} & 3.96 & 2.80 & 3.56 & \textbf{1.52} \\
100 & 94 & 265 & 870 & 161 & \textbf{129} & 2.17 & 1.29 & 0.93 & \textbf{0.75} & 15 & 53 & 150 & 312 & 92 & \textbf{68} & 4.53 & 3.16 & 2.33 & \textbf{1.39} \\
125$^\dagger$ & 133 & 380 & 678 & 231 & \textbf{192} & 2.20 & 1.20 & 0.65 & \textbf{0.52} & 20$^\dagger$ & 95 & 278 & 601 & 158 & \textbf{129} & 2.39 & 2.12 & 1.54 & \textbf{1.08} \\
150 & 186 & 531 & 1277 & 303 & \textbf{260} & 1.98 & 0.73 & \textbf{0.40} & 0.47 & 25 & 175 & 529 & 1011 & 275 & \textbf{236} & 1.74 & 1.55 & 0.61 & \textbf{0.51} \\
175$^\dagger$ & 244 & 699 & 1399 & 389 & \textbf{352} & 1.94 & 0.81 & 0.48 & \textbf{0.44} & 28$^\dagger$ & 204 & 610 & 1462 & 313 & \textbf{277} & 1.32 & 1.18 & 0.57 & \textbf{0.48} \\
200 & 310 & 901 & 1429 & 498 & \textbf{448} & 1.61 & 0.84 & \textbf{0.31} & 0.34 & 30 & 256 & 777 & 1698 & 386 & \textbf{344} & 1.19 & 0.96 & 0.46 & \textbf{0.41} \\
\bottomrule
\end{tabular}
\end{table}

SSA reaches the target with about half the solves of E for $p=3$ and with 58-69\% for $p=2$ once $Q\geq10$. On the smallest instances ($Q\leq5$) all methods need about $Q$ solves. The area heuristic A, which uses the same hull search, needs more solves than SSA for $p=3$ ($n\ge8$ on the TSP) and about as many for $p=2$. Against E, most of the saving therefore comes from best-first ordering of the hull facets, and the learned order adds a further 10-32\% for $p=3$, a margin that narrows as $n$ grows. SSA needs fewer solves than A on 77 of 82 knapsack and 76 of 81 TSP instances with $p=3$. HB needs about 0.8–1.5 times as many solves as E for
$p=2$ and more than E for $p=3$ (except for TSP $n=5$ and $n=10$). 
The $Q$ points found by SSA have the lowest HV gap or are within 0.3 percentage points of the lowest gap, which is then attained by A, in every setting except TSP with $p=3$ and $n=5$. The results on unseen sizes align with those for neighboring training sizes, so one scorer per problem and number of objectives covers the full range of sizes.

\subsection{Fixed-Budget Evaluation}
\label{sec:fixed_budget}
In fixed-budget evaluation, every method receives the same budget of $Q$ solves ($Q$ as in Section~\ref{sec:fixed_target}). E, A, and SSA ($\tau=0$) are stopped after $Q$ solves, while H solves $Q$ uniformly spread weights and HB solves the first $Q$ bisection weights. Table~\ref{tab:budget_id} reports the number of reference ESN points found and their HV gap on 10 instances per training size.

\begin{table}[!ht]
\centering
\caption{Fixed Budget of $Q$ Solves.}
\label{tab:budget_id}
\fontsize{6.8}{8.4}\selectfont\setlength{\tabcolsep}{1.45pt}
\begin{tabular}{@{}rrrrrrr|rrrrr|rrrrrrr|rrrrr@{}}
\toprule
\multicolumn{12}{c|}{\textbf{Knapsack}} & \multicolumn{12}{c|}{\textbf{TSP}} \\
\cmidrule(r{6pt}){1-12}\cmidrule{13-24}
 & & \multicolumn{5}{c|}{ESN points found} & \multicolumn{5}{c|}{HV gap (\%)} & & & \multicolumn{5}{c|}{ESN points found} & \multicolumn{5}{c}{HV gap (\%)} \\
\cmidrule(lr){3-7}\cmidrule(lr{6pt}){8-12}\cmidrule(lr){15-19}\cmidrule(l){20-24}
$n$ & $Q$ & E & H & HB & A & SSA & E & H & HB & A & SSA & $n$ & $Q$ & E & H & HB & A & SSA & E & H & HB & A & SSA \\
\midrule
\multicolumn{12}{l}{\textit{$p=2$}} & \multicolumn{12}{l}{\textit{$p=2$}} \\
50 & 5 & 4.7 & 4.7 & 4.7 & 4.8 & \textbf{5.0} & 15.86 & 9.14 & 9.14 & 8.17 & \textbf{5.86} & 5 & 2 & \textbf{1.9} & \textbf{1.9} & \textbf{1.9} & \textbf{1.9} & \textbf{1.9} & \textbf{69.50} & \textbf{69.50} & \textbf{69.50} & \textbf{69.50} & \textbf{69.50} \\
75 & 8 & 5.9 & 6.6 & 6.5 & 7.4 & \textbf{7.7} & 18.62 & 5.54 & 6.57 & 2.90 & \textbf{2.23} & 10 & 4 & \textbf{4.0} & 3.7 & 3.8 & \textbf{4.0} & \textbf{4.0} & 14.61 & 22.98 & 17.74 & \textbf{11.68} & \textbf{11.68} \\
100 & 11 & 7.4 & 9.4 & 9.0 & 10.3 & \textbf{10.7} & 16.45 & 2.70 & 3.42 & 1.55 & \textbf{1.09} & 15 & 7 & 5.6 & 6.4 & 6.4 & \textbf{6.8} & \textbf{6.8} & 16.97 & 7.47 & 7.91 & 3.58 & \textbf{3.18} \\
150 & 17 & 10.6 & 12.8 & 12.8 & 15.4 & \textbf{16.0} & 15.04 & 2.34 & 2.34 & 0.88 & \textbf{0.67} & 25 & 14 & 9.1 & 11.8 & 11.1 & 13.3 & \textbf{13.6} & 19.21 & 2.73 & 3.31 & \textbf{0.97} & 1.32 \\
200 & 20 & 12.2 & 16.9 & 15.7 & 18.1 & \textbf{19.1} & 14.15 & 1.33 & 1.74 & 0.79 & \textbf{0.56} & 30 & 19 & 11.6 & 14.9 & 14.7 & 17.6 & \textbf{17.9} & 15.79 & 1.28 & 1.49 & \textbf{0.47} & 0.50 \\
\midrule
\multicolumn{12}{l}{\textit{$p=3$}} & \multicolumn{12}{l}{\textit{$p=3$}} \\
50 & 26 & 11.5 & 17.1 & 16.0 & 18.4 & \textbf{21.2} & 19.55 & 4.98 & 6.27 & 5.75 & \textbf{2.16} & 5 & 3 & 2.0 & \textbf{2.8} & \textbf{2.8} & 2.1 & 2.5 & \textbf{22.75} & 22.89 & 22.89 & 29.33 & 22.92 \\
75 & 60 & 24.9 & 36.3 & 34.7 & 33.9 & \textbf{48.6} & 18.35 & 4.62 & 4.78 & 11.79 & \textbf{1.48} & 10 & 16 & 8.1 & 10.6 & 11.5 & 11.8 & \textbf{14.0} & 27.19 & 14.97 & 15.44 & 16.91 & \textbf{4.87} \\
100 & 94 & 38.1 & 55.3 & 53.1 & 50.9 & \textbf{77.7} & 20.23 & 3.08 & 3.77 & 7.02 & \textbf{1.13} & 15 & 53 & 21.9 & 31.5 & 31.0 & 30.2 & \textbf{45.8} & 25.03 & 7.67 & 9.03 & 21.49 & \textbf{1.72} \\
150 & 186 & 72.4 & 116.0 & 110.1 & 112.9 & \textbf{156.1} & 17.04 & 2.37 & 2.64 & 2.59 & \textbf{0.96} & 25 & 175 & 65.7 & 97.2 & 97.4 & 108.9 & \textbf{141.5} & 17.08 & 3.23 & 3.39 & 2.50 & \textbf{0.67} \\
200 & 310 & 116.5 & 180.3 & 162.5 & 204.8 & \textbf{249.8} & 18.78 & 1.64 & 2.11 & 1.12 & \textbf{0.72} & 30 & 256 & 92.1 & 147.5 & 135.5 & 172.1 & \textbf{217.2} & 23.72 & 2.88 & 3.81 & 1.81 & \textbf{0.78} \\
\bottomrule
\end{tabular}
\end{table}

SSA finds the most ESN points and has the lowest HV gap at every size except on the smallest TSP instances ($Q\leq4$), where all methods are within one point of each other, and on TSP with $p=2$ and $n\in\{25,30\}$, where the HV gap of A is lower by 0.35 and 0.03 percentage points, respectively. For $p=3$, 81-84\% (knapsack) and 81-88\% (TSP, $n\geq10$) of its solves return a new ESN point, against 54-74\% for A, 56-66\% for H and 36-51\% for E. At a fixed budget, SSA thus finds more ESN points than the other methods; for $p=3$, more than A on 49 of 50 knapsack and 44 of 50 TSP instances.

\section{Conclusions}
\label{sec:conclusion}
Exact algorithms find all ESN points, but they need about two ($p=2$) to three ($p=3$) weighted-sum solves per ESN point, because they must solve every stage, including the many that only confirm a facet of the final hull. Since a complete run needs the same number of solves whatever the order (Observation~\ref{obs:count}), savings can come only from finding points earlier and stopping sooner. With the calibrated threshold, SSA found at least 83.8\% of the ESN points on the knapsack, and at least 90.8\% on the TSP, with 1.17-1.95 solves per point found and in 44-84\% of the time of the complete hull search. SSA found $Q$ ESN points with about half the solves of ExA for $p=3$, and with the same number of solves it found the most ESN points with the lowest HV gap in almost all settings. One scorer per problem and number of objectives served all instance sizes, including sizes not seen in training. The ablation shows that the learned order helps most for the knapsack with three objectives, that the learned stop meets its recall target more consistently than size-based stops, and that on the TSP, simple size-based rules are competitive. SSA is most useful when a large part of the front is needed quickly, or when the number of solves is limited. Methods that solve the weighted-sum problem for a fixed set of weights, such as uniformly spread weights \citep{Li2021, Chagas2022}, could use SSA's facet selection when paired with an exact solver.

SSA has a few limitations. Its recall target holds on instances that resemble the validation instances, not for each instance, and recall degrades under strong distribution shift. A search that stops early has not certified its open facets, so its points cannot replace the complete ESN set where a valid bound set is required. Several directions remain open. In this study, SSA was applied only to problems with $p=2$ and $p=3$. The facet search and the weights extend to any number of objectives, but some features, such as the length of a segment and the area of a triangle, are specific to these cases. Moreover, the computational cost of training grows with $p$. The time spent outside Gurobi, in hull updates and scoring, could be reduced by solving facets in rounds: all open facets that score above a threshold are solved before a single hull update, and a facet in the round is skipped without a solve if a point found earlier in the round lies beyond it, as in the precalculation of ExA. In our experiments, this variant did not improve on SSA. It solves the lower-scoring facets of a round before the better facets created by the points just found, and these lower-scoring facets are often facets of the final hull, so their solves find nothing. This points to the main remaining cost: most solves that return no new point only confirm facets of the final hull. A scorer that recognizes such facets more reliably would bring the SP-ratio closer to 1. Such a scorer could be trained on stages visited by the learned order rather than in random order, and the calibration of $\tau$ could be given a finite-sample guarantee by distribution-free risk control, so that the recall target holds with a stated confidence on new instances.

\section*{Acknowledgments}
This work was supported by the Anusandhan National Research Foundation (ANRF), Government of India [Grant No. ANRF/ECRG/2025/000267/ENS].

\bibliographystyle{plainnat}
\bibliography{references}

\clearpage
\begin{appendices}

\section{Calibration of the Stopping Threshold}
\label{app:calibration}
\begin{figure}[!ht]
    \centering
    \includegraphics[width=0.9\textwidth]{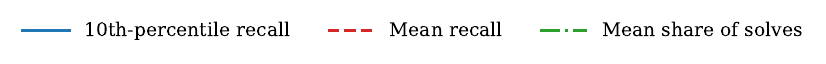}
    \vspace{0.5em}
    \begin{subfigure}[b]{0.48\textwidth}
        \centering
        \includegraphics[width=\textwidth]{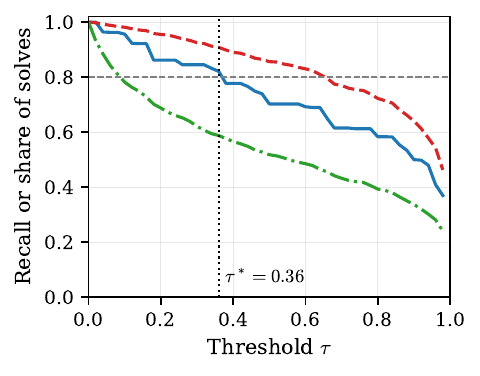}
        \caption{Knapsack, $p=2$}
        \label{fig:cal_ks_p2}
    \end{subfigure}
    \hfill
    \begin{subfigure}[b]{0.48\textwidth}
        \centering
        \includegraphics[width=\textwidth]{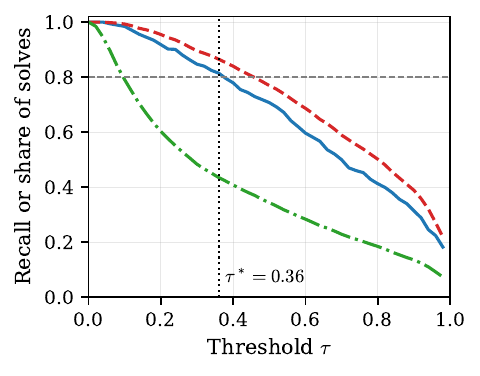}
        \caption{Knapsack, $p=3$}
        \label{fig:cal_ks_p3}
    \end{subfigure}

    \vspace{1em}
    \begin{subfigure}[b]{0.48\textwidth}
        \centering
        \includegraphics[width=\textwidth]{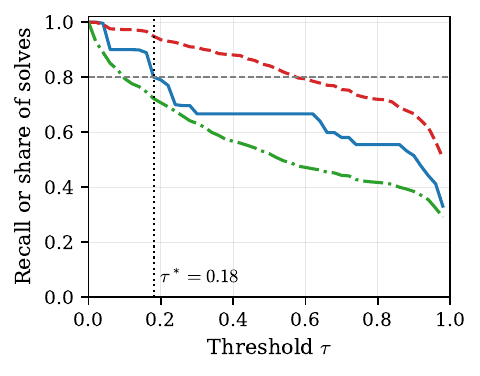}
        \caption{TSP, $p=2$}
        \label{fig:cal_tsp_p2}
    \end{subfigure}
    \hfill
    \begin{subfigure}[b]{0.48\textwidth}
        \centering
        \includegraphics[width=\textwidth]{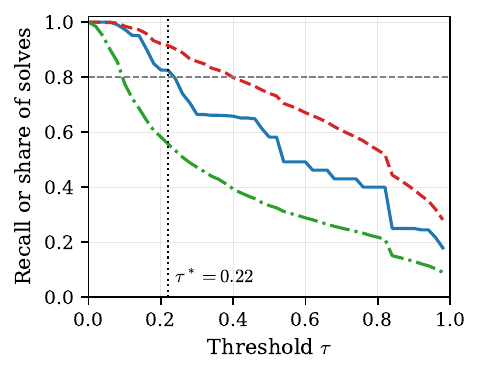}
        \caption{TSP, $p=3$}
        \label{fig:cal_tsp_p3}
    \end{subfigure}
    \caption{Recall and Solves of SSA as Functions of the Stopping Threshold on the Validation Instances.}
    \label{fig:calibration}
\end{figure}

Figure~\ref{fig:calibration} shows, for every threshold $\tau$ on the grid
$\{0,0.02,\ldots,0.98\}$, the recall and the mean share of the solves of the complete run ($\tau=0$) used before stopping on the 40 validation instances
of each problem. The horizontal dashed line marks the recall target of 0.8, and the vertical dotted line marks the calibrated threshold $\tau^*$.

\section{Time per Solve}
\label{app:timing}
The ratios compare total time per instance (time per solve $\times$ number of solves). Times come from a separate run, so the ratios differ slightly from Table~\ref{tab:overall_results}.
\begin{table}[!ht]
\centering
\caption{Time per Solve Inside and Outside Gurobi (ms per Solve).}
\label{tab:timing}
\scriptsize\setlength{\tabcolsep}{2.4pt}
\begin{tabular}{@{}r|rr|rr|rr|rr|r|rr|rr|rr|rr@{}}
\toprule
\multicolumn{9}{c|}{\textbf{Knapsack}} & \multicolumn{9}{c}{\textbf{TSP}} \\
\midrule
 & \multicolumn{2}{c|}{E} & \multicolumn{2}{c|}{$SSA_{0}$($\tau=0$)} & \multicolumn{2}{c|}{$SSA_{\tau^*}$($\tau=\tau^*$)} & \multicolumn{2}{c|}{Ratio} & & \multicolumn{2}{c|}{E} & \multicolumn{2}{c|}{$SSA_{0}$($\tau=0$)} & \multicolumn{2}{c|}{$SSA_{\tau^*}$($\tau=\tau^*$)} & \multicolumn{2}{c}{Ratio} \\
$n$ & Gur. & oth. & Gur. & oth. & Gur. & oth. & $\frac{SSA_{\tau^*}}{E}$ & $\frac{SSA_{\tau^*}}{SSA_{0}}$ & $n$ & Gur. & oth. & Gur. & oth. & Gur. & oth. & $\frac{SSA_{\tau^*}}{E}$ & $\frac{SSA_{\tau^*}}{SSA_{0}}$ \\
\midrule
\multicolumn{9}{@{}l|}{\textit{$p=2$}} & \multicolumn{9}{l}{\textit{$p=2$}} \\
50 & 0.20 & 0.05 & 0.17 & 0.07 & 0.16 & 0.08 & 0.584 & 0.600 & 5 & 0.12 & 0.08 & 0.10 & 0.09 & 0.10 & 0.09 & 0.766 & 0.840 \\
75 & 0.37 & 0.05 & 0.34 & 0.07 & 0.31 & 0.09 & 0.545 & 0.560 & 10 & 0.36 & 0.08 & 0.36 & 0.11 & 0.36 & 0.13 & 0.764 & 0.719 \\
100 & 0.60 & 0.07 & 0.61 & 0.09 & 0.60 & 0.12 & 0.587 & 0.569 & 15 & 0.79 & 0.11 & 0.82 & 0.15 & 0.78 & 0.16 & 0.753 & 0.704 \\
150 & 0.76 & 0.09 & 0.77 & 0.12 & 0.77 & 0.13 & 0.599 & 0.590 & 25 & 4.16 & 0.22 & 4.25 & 0.27 & 4.15 & 0.29 & 0.745 & 0.722 \\
200 & 0.93 & 0.11 & 0.93 & 0.14 & 0.92 & 0.16 & 0.544 & 0.538 & 30 & 6.11 & 0.27 & 6.15 & 0.33 & 6.03 & 0.34 & 0.677 & 0.670 \\
\midrule
\multicolumn{9}{@{}l|}{\textit{$p=3$}} & \multicolumn{9}{l}{\textit{$p=3$}} \\
50 & 0.15 & 0.10 & 0.16 & 0.08 & 0.16 & 0.12 & 0.538 & 0.576 & 5 & 0.10 & 0.09 & 0.10 & 0.10 & 0.11 & 0.15 & 0.731 & 0.679 \\
75 & 0.36 & 0.25 & 0.36 & 0.11 & 0.31 & 0.16 & 0.335 & 0.445 & 10 & 0.40 & 0.14 & 0.41 & 0.13 & 0.40 & 0.17 & 0.521 & 0.528 \\
100 & 0.63 & 0.32 & 0.65 & 0.14 & 0.66 & 0.20 & 0.378 & 0.465 & 15 & 0.99 & 0.26 & 1.03 & 0.19 & 1.04 & 0.24 & 0.566 & 0.611 \\
150 & 0.76 & 0.86 & 0.77 & 0.20 & 0.78 & 0.28 & 0.302 & 0.515 & 25 & 4.99 & 1.06 & 5.02 & 0.37 & 5.35 & 0.46 & 0.473 & 0.579 \\
200 & 0.98 & 3.00 & 0.97 & 0.29 & 1.00 & 0.44 & 0.147 & 0.473 & 30 & 7.51 & 1.77 & 7.58 & 0.46 & 7.77 & 0.55 & 0.509 & 0.638 \\
\bottomrule
\end{tabular}
\end{table}

\section{Learned order versus learned stopping rule}
\label{sec:ablation}
SSA makes two learned decisions: which open stage to solve next (order) and when to end the search (stop). To measure what each contributes and to compare SSA with stops based on a geometric gap, in the spirit of sandwich and chord algorithms, we keep SSA's hull search unchanged and vary only these two decisions. A variant is written as order/stop, and each of the two decisions is made with one of three measures of a stage: its learned score, its room feature, which measures how far beyond the stage a new point can lie, or its area (the length of a segment for $p=2$), as in heuristic A. The order solves next the open stage that is largest in the chosen measure. The stop ends the search as soon as the largest value of the chosen measure among all open stages falls below a threshold, that is, when no open stage remains promising by that measure. These thresholds are $\tau$ (learned score), $\theta_1$ (room), and $\theta_2$ (area). The threshold for each of the nine variants is calibrated separately on the validation instances using the rule in Equation~\eqref{eq:tau_calibration}. In particular, $\tau$ is recalibrated for each order, because a different order solves the stages in a different sequence, and only learned/learned, which is SSA itself, recovers $\tau^*$. Table~\ref{tab:ablation} reports all nine variants on the test instances of Table~\ref{tab:overall_results}, pooled over the sizes.

\begin{table}[!ht]
\centering
\caption{Variants with Different Orders and Stopping Rules.}
\label{tab:ablation}
\scriptsize\setlength{\tabcolsep}{3pt}
\begin{tabular}{@{}ll|rrrrr|rrrrr@{}}
\toprule
 & & \multicolumn{5}{c|}{\textbf{Knapsack}} & \multicolumn{5}{c}{\textbf{TSP}} \\
Order & Stop & Rec. & Cov. & $k$ & SP & $t$-ratio & Rec. & Cov. & $k$ & SP & $t$-ratio \\
\midrule
\multicolumn{2}{@{}l|}{\textit{$p=2$}} & \multicolumn{5}{c|}{} & \multicolumn{5}{c}{} \\
\textbf{learned} & \textbf{learned} & 89.7 & 92 & \textbf{19.2} & \textbf{1.21} & 0.577 & 96.3 & \textbf{100} & 18.0 & 1.42 & 0.704 \\
 & room & 91.9 & 92 & 22.9 & 1.41 & 0.634 & 86.1 & 84 & \textbf{14.6} & \textbf{1.29} & \textbf{0.508} \\
 & area & 86.0 & 78 & 20.1 & 1.32 & \textbf{0.547} & 88.1 & 88 & 15.2 & 1.31 & 0.540 \\
room & learned & 90.5 & 90 & 21.2 & 1.32 & 0.633 & 97.3 & 94 & 20.4 & 1.60 & 0.836 \\
 & room & 87.0 & 82 & 21.0 & 1.36 & 0.563 & 87.1 & 90 & 16.1 & 1.41 & 0.564 \\
 & area & \textbf{92.0} & 94 & 22.5 & 1.38 & 0.628 & 85.8 & 80 & 15.5 & 1.38 & 0.537 \\
area & learned & 90.4 & \textbf{96} & 20.2 & 1.26 & 0.591 & \textbf{98.2} & 98 & 19.7 & 1.53 & 0.794 \\
 & room & 91.0 & 94 & 22.3 & 1.39 & 0.606 & 88.9 & 88 & 15.8 & 1.35 & 0.547 \\
 & area & 90.6 & 92 & 22.6 & 1.41 & 0.605 & 88.3 & 86 & 15.3 & 1.32 & 0.514 \\
\midrule
\multicolumn{2}{@{}l|}{\textit{$p=3$}} & \multicolumn{5}{c|}{} & \multicolumn{5}{c}{} \\
\textbf{learned} & \textbf{learned} & 85.4 & 88 & \textbf{235.0} & \textbf{1.54} & \textbf{0.179} & 93.1 & 98 & 222.1 & 1.87 & 0.484 \\
 & room & 70.8 & 72 & 348.1 & 2.74 & 0.249 & 92.6 & 96 & 325.5 & 2.76 & 0.667 \\
 & area & \textbf{99.3} & \textbf{100} & 442.3 & 2.49 & 0.323 & 94.3 & 98 & 236.0 & 1.97 & 0.496 \\
room & learned & 94.7 & 96 & 413.9 & 2.44 & 0.307 & \textbf{99.4} & \textbf{100} & 363.8 & 2.88 & 0.782 \\
 & room & 87.9 & 94 & 345.7 & 2.19 & 0.234 & 84.8 & 90 & 236.3 & 2.19 & 0.461 \\
 & area & 87.4 & 92 & 356.1 & 2.27 & 0.241 & 82.0 & 84 & 232.6 & 2.23 & 0.445 \\
area & learned & 89.2 & 98 & 284.0 & 1.78 & 0.205 & 91.6 & 90 & 224.4 & 1.93 & 0.477 \\
 & room & 90.5 & 90 & 380.1 & 2.34 & 0.260 & 87.8 & 90 & 232.9 & 2.09 & 0.430 \\
 & area & 89.1 & 92 & 318.1 & 1.99 & 0.211 & 85.6 & 90 & \textbf{196.0} & \textbf{1.80} & \textbf{0.362} \\
\bottomrule
\end{tabular}
\end{table}

On the knapsack, SSA uses the fewest solves of all variants ($p=2$: 19.2; $p=3$: 235, with coverage 88\% against the 90\% target). On the TSP, non-learned variants meet the target with fewer solves (area/area, $p=3$: 196 vs 222; room/room, $p=2$: 16.1 vs 18.0), because the calibrated stop of SSA overshoots the target recall (93.1\% and 96.3\%). The rule-based stop falls below the coverage target in 9 of the 24 variants that use it (coverage 72-88\%), whereas the learned threshold misses it only once, by one instance.

\section{A reinforcement learning alternative method}
\label{sec:drl}
Before SSA, weight selection was formulated as a Markov decision process, and a policy was learned using Proximal Policy Optimization (PPO). In each episode, the agent works on one instance, and at each step it either selects a weight vector from a uniform fixed grid on the simplex (101 weights for $p=2$, 496 for $p=3$) as an action or it selects a stop action, which stops the search on the current instance. A solved weight is masked for the rest of the episode, and the episode ends when the agent stops or after a budget of solves set close to the number of solves of the exact algorithm for the size. The selected weight is solved by Gurobi, and if an ESN point is returned, it is added to the agent's set. The state contains the instance data; the points found and their hypervolume; the number of solves since the last new point; the current frontier; and, for each grid weight, whether it was solved and what it returned. The items or cities and the gaps or facets are encoded by permutation-invariant networks, the grid weights by a convolutional network, and the actor and the critic are multilayer perceptrons on the resulting 512-dimensional state. A new ESN point earns a reward of 10 for the first two points and $5+5B$ afterward, where $B\in[0,1]$ is larger for a point in a sparsely covered part of the frontier. A solve without a new point costs $0.3u$, where $u$ is the number of consecutive solves without a new point, and stopping with fewer than three points costs 5. One policy was trained per problem, number of objectives, and size, for 5 million steps.

Table~\ref{tab:drl} compares SSA ($\tau=\tau^*$) with DRL on the test instances of Table~\ref{tab:overall_results}. The grid recall is the share of the ESN points that are optimal for at least one grid weight, so it bounds the recall of DRL.

\begin{table}[!ht]
\centering
\caption{Result of SSA versus DRL.}
\label{tab:drl}
\scriptsize\setlength{\tabcolsep}{2.4pt}
\begin{tabular}{@{}r|rrr|rr|rr|rr|rr|rr|r@{}}
\toprule
 & \multicolumn{3}{c|}{$m$} & \multicolumn{2}{c|}{Recall (\%)} & \multicolumn{2}{c|}{$k$} & \multicolumn{2}{c|}{SP-ratio} & \multicolumn{2}{c|}{$t$-ratio} & \multicolumn{2}{c|}{TPP (ms)} & Grid \\
$n$ & SSA & E & DRL & SSA & DRL & SSA & DRL & SSA & DRL & SSA & DRL & SSA & DRL & recall (\%) \\
\midrule
\multicolumn{15}{@{}l}{\textit{Knapsack, $p=2$}} \\
50 & 8.3 & 9.3 & 7.1 & \textbf{89.2} & 76.3 & 10.5 & 20.0 & \textbf{1.27} & 2.82 & 0.690 & 5.039 & \textbf{0.29} & 2.47 & 97.8 \\
75 & 11.2 & 12.6 & 10.1 & \textbf{88.9} & 80.2 & 14.0 & 30.0 & \textbf{1.25} & 2.97 & 0.614 & 3.324 & \textbf{0.49} & 2.93 & 96.8 \\
100 & 15.0 & 16.5 & 11.6 & \textbf{90.9} & 70.3 & 17.7 & 22.7 & \textbf{1.18} & 1.96 & 0.586 & 1.564 & \textbf{0.76} & 2.62 & 95.2 \\
150 & 19.5 & 21.6 & 15.9 & \textbf{90.3} & 73.6 & 24.3 & 40.0 & \textbf{1.25} & 2.52 & 0.607 & 1.808 & \textbf{1.01} & 3.69 & 91.7 \\
200 & 25.4 & 28.5 & 24.2 & \textbf{89.1} & 84.9 & 29.7 & 60.0 & \textbf{1.17} & 2.48 & 0.550 & 1.757 & \textbf{1.22} & 4.08 & 93.7 \\
\midrule
\multicolumn{15}{@{}l}{\textit{Knapsack, $p=3$}} \\
50 & 36.2 & 40.9 & 19.9 & \textbf{88.5} & 48.7 & 61.7 & 71.9 & \textbf{1.70} & 3.61 & 0.623 & 3.061 & \textbf{0.55} & 4.90 & 86.2 \\
75 & 71.8 & 83.8 & 46.1 & \textbf{85.7} & 55.0 & 108.9 & 132.3 & \textbf{1.52} & 2.87 & 0.337 & 1.610 & \textbf{0.67} & 4.95 & 81.7 \\
100 & 90.4 & 107.2 & 58.9 & \textbf{84.3} & 54.9 & 137.0 & 175.4 & \textbf{1.52} & 2.98 & 0.373 & 1.360 & \textbf{1.16} & 6.51 & 75.8 \\
150 & 206.7 & 234.4 & 120.5 & \textbf{88.2} & 51.4 & 332.0 & 286.2 & \textbf{1.61} & 2.38 & 0.300 & 0.831 & \textbf{1.53} & 7.27 & 63.9 \\
200 & 360.1 & 429.9 & 224.0 & \textbf{83.8} & 52.1 & 535.4 & 496.0 & \textbf{1.49} & 2.21 & 0.141 & 0.480 & \textbf{1.89} & 10.40 & 52.9 \\
\midrule
\multicolumn{15}{@{}l}{\textit{TSP, $p=2$}} \\
5 & 3.0 & 3.0 & 2.5 & \textbf{100.0} & 83.3 & 4.2 & 7.6 & \textbf{1.40} & 3.04 & 0.989 & 8.001 & \textbf{0.25} & 2.39 & 100.0 \\
10 & 6.5 & 6.7 & 5.3 & \textbf{97.0} & 79.1 & 8.5 & 20.0 & \textbf{1.31} & 3.77 & 0.718 & 4.021 & \textbf{0.54} & 3.72 & 98.5 \\
15 & 10.0 & 10.2 & 8.3 & \textbf{98.0} & 81.4 & 14.1 & 23.1 & \textbf{1.41} & 2.78 & 0.744 & 1.825 & \textbf{1.20} & 3.54 & 99.0 \\
25 & 18.9 & 19.2 & 12.4 & \textbf{98.4} & 64.6 & 27.5 & 31.2 & \textbf{1.46} & 2.52 & 0.741 & 0.730 & \textbf{5.53} & 8.30 & 92.2 \\
30 & 24.9 & 26.6 & 17.5 & \textbf{93.6} & 65.8 & 35.5 & 36.2 & \textbf{1.43} & 2.07 & 0.677 & 0.609 & \textbf{8.06} & 10.31 & 89.5 \\
\midrule
\multicolumn{15}{@{}l}{\textit{TSP, $p=3$}} \\
5 & 4.5 & 4.6 & 2.6 & \textbf{97.8} & 56.5 & 8.1 & 4.5 & 1.80 & \textbf{1.73} & 0.702 & 2.774 & \textbf{0.38} & 2.60 & 100.0 \\
10 & 21.5 & 23.6 & 10.0 & \textbf{91.1} & 42.4 & 36.2 & 28.1 & \textbf{1.68} & 2.81 & 0.525 & 1.191 & \textbf{0.86} & 4.20 & 88.4 \\
15 & 58.0 & 61.7 & 28.9 & \textbf{94.0} & 46.8 & 108.6 & 78.1 & \textbf{1.87} & 2.70 & 0.544 & 0.714 & \textbf{1.98} & 5.22 & 81.6 \\
25 & 202.9 & 223.5 & 108.9 & \textbf{90.8} & 48.7 & 360.5 & 262.4 & \textbf{1.78} & 2.41 & 0.462 & 0.346 & \textbf{8.89} & 12.38 & 64.4 \\
30 & 305.6 & 322.8 & 171.9 & \textbf{94.7} & 53.3 & 597.0 & 431.6 & \textbf{1.95} & 2.51 & 0.496 & 0.365 & \textbf{14.26} & 18.61 & 57.4 \\
\bottomrule
\end{tabular}
\end{table}

SSA found more ESN points than DRL at every size, 83.8-100\% against 64.6-84.9\% for $p=2$ and 42.4-56.5\% for $p=3$. Per point found, DRL took 1.3-9.7 times as long as SSA (TPP). For $p=2$, the grid reaches 89.5-100\% of the ESN points, so the gap comes from the policies. They solved more weights than SSA, so they have a high SP-ratio, and took longer than CAN at all knapsack sizes and at $n\leq15$ for the TSP. For $p=3$, the grid itself limits the recall: it reaches only 52.9-57.4\% of the ESN points at the largest sizes, because many ESN points are optimal only in small regions of the weight space that contain no grid weight. The policy also stopped early, at about half the points. On the two largest TSP sizes, DRL therefore has a lower $t$-ratio than SSA, but at a much lower recall (48.7-65.8\% against 90.8-98.4\%) and with a higher time per point found. SSA solves the normals of the facets of the current hull, so it is not limited to a grid.

\section{Proofs}
\label{sec:proofs}
This appendix proves the results stated in Section~\ref{sec:ssa} and uses the notation defined there.

\begin{proof}[Proof of Lemma~\ref{lem:update}]
Let $F$ be a facet of $P$ with weight $\bm\lambda_F$ and value $b_F=\bm\lambda_F^\top\bm r_F^1$, so that $\bm\lambda_F^\top\bm u\le b_F$ for all $\bm u\in P$. If $\bm r^*$ is not beyond $F$, the inequality also holds for $\bm r^*$, hence for the whole new hull, and $F$ still lies on its boundary, so it remains a facet. If $\bm r^*$ is beyond $F$, the plane of $F$ no longer bounds the new hull, so $F$ is not a facet. Every vertex of the new hull is a vertex of $P$ or $\bm r^*$. Hence a facet $G$ of the new hull that does not contain $\bm r^*$ satisfies $G\subseteq P$, and its plane bounds the new hull, so $G$ is a facet of $P$ that $\bm r^*$ is not beyond.
\end{proof}

\begin{proof}[Proof of Lemma~\ref{lem:positive}]
Let $\bm\lambda\neq\bm 0$ be the outward normal of a facet $F\ni\bm y$, so $\bm\lambda^\top\bm u\le\bm\lambda^\top\bm y$ for every vertex $\bm u$ of the hull. Suppose $\lambda_q=\min_k\lambda_k\le0$. Then $\bm\lambda^\top\bm d^q-\bm\lambda^\top\bm y=\sum_k\lambda_k(2S-y_k)-M\lambda_q$. Terms with $\lambda_k>0$ are $>0$ and terms with $\lambda_k<0$
are at least $-3S|\lambda_q|$, so the sum is at least $|\lambda_q|(M-9S)>0$ if $\lambda_q<0$, and positive if $\lambda_q=0$. Hence $\bm d^q$ lies strictly beyond $F$, a contradiction.
\end{proof}

\begin{proof}[Proof of Proposition~\ref{prop:exact}]
For $p=3$, the dummy $\bm d^q$ has value $\bm\lambda^\top\bm d^q=2S-M\lambda_q$, while every feasible point has value at least $-S$, so the dummy is worse than every feasible point whenever $2S-M\lambda_q<-S$, that is, $\lambda_q>3S/M=\eta$. For $p=2$, the search starts from the weights $(1-\varepsilon,\varepsilon)$ and $(\varepsilon,1-\varepsilon)$, so it covers the weights with $\lambda_q>\varepsilon=\eta$. Each solve either closes a stage or adds a point outside the current hull, which is a new point of the finite set $\mathcal{Y}$. Each addition to $\mathcal Y$ creates at most 2 segments ($p=2$) or $2V-4$ facets ($p=3$, all its facets are triangles, so $3F=2E$, and Euler's formula gives $V-E+F=2$), where $V\le|\mathcal Y|+3$ is the number of hull vertices, so finitely many stages are created, and each is closed at most once. Hence SSA stops after finitely many solves, and with $\tau=0$ it stops only when every stage has been closed. Suppose SSA has stopped but has not found an ESN point $\bm y^*$ whose region of optimal weights meets $\{\bm\lambda:\lambda_q>\eta\ \forall q\}$. Since $\bm y^*$ is a vertex of $\operatorname{conv}(\mathcal Y)$, this region is full-dimensional, so it contains a weight $\bm\lambda$ with all $\lambda_q>\eta$ for which $\bm y^*$ is the unique optimum. Let $\bm v$ be the best point of the final hull for $\bm\lambda$. It is a found point because, for such weights, the dummy points are worse than every feasible point. Since $\bm y^*$ is the unique optimum and $\bm v\neq\bm y^*$, $\bm\lambda^\top(\bm y^*-\bm v)>0$. The weights for which $\bm v$ is the best point of the hull form a region whose corners are the weights $\bm\mu_j$ of the stages $F_j$ that contain $\bm v$ (these weights are strictly positive). If $p=2$ and $\bm v$ is an endpoint of the chain, one corner $\bm\mu$ is an initial weight, for which $\bm v$ is optimal, so $\bm\mu^\top\bm y^*\le\bm\mu^\top\bm v$. So $\bm\lambda=\sum_j\alpha_j\bm\mu_j$ with $\alpha_j\ge0$ and $\sum_j\alpha_j=1$. Then $\sum_j\alpha_j\,\bm\mu_j^\top(\bm y^*-\bm v)=\bm\lambda^\top(\bm y^*-\bm v)>0$, so $\bm\mu_j^\top\bm y^*>\bm\mu_j^\top\bm v$ for at least one $j$, meaning $\bm y^*$ lies beyond the stage $F_j$, which contains $\bm v$. Solving $F_j$ would therefore have returned a point beyond it, so $F_j$ could not have been closed, which is a contradiction.
\end{proof}

\begin{proof}[Proof of Observation~\ref{obs:count}]
Each solve either adds a point or closes a stage. A closed stage is never removed, since no point lies beyond it, so the closed stages are exactly the stages of the final hull, and each is solved once. By Proposition~\ref{prop:exact} and the assumption, the points added are exactly the $m$ ESN points. For $p=2$, two of them come from the initial solves, and $m-2$ from stage solves, and the final hull has $m-1$ stages, the segments between consecutive ESN points. So, the total is $2+(m-2)+(m-1)=2m-1$. For $p=3$, the final hull has $V=m+3$ vertices (the ESN points and the three dummies). Every facet except the triangle of the three dummies contains a feasible point and therefore has a strictly positive weight by Lemma~\ref{lem:positive}, so the final hull has $2V-5=2m+1$ stages. There are $m$ solves that return a new ESN point and $2m+1$ solves that close a stage, so the total is $m+(2m+1)=3m+1$.
\end{proof}

\end{appendices}

\end{document}